\documentclass{style/primelab}

\usepackage{amsmath}
\usepackage{amssymb}
\usepackage{algorithm}
\usepackage{algpseudocode}
\usepackage{float}

\title{Prime-HOI: Mutual Priming for Template-Guided Metric Hand-Object Reconstruction}

\author[1]{Junhao He}
\author[2]{William Li}
\author[3]{Zisu Li}
\author[4]{Yicheng Jiang}
\author[5]{Jiaxu Wang}
\author[1]{Steven Chen}
\author[1]{Min Woo Kim}
\author[1]{Adam Thomas Clare}
\author[1]{Chao Liu$^{\ast}$}
\contribution[*]{Corresponding author}

\affiliation[1]{The University of British Columbia}
\affiliation[2]{The University of Chicago}
\affiliation[3]{Nanyang Technological University}
\affiliation[4]{The Hong Kong University of Science and Technology}
\affiliation[5]{The Chinese University of Hong Kong}

\abstract{
Reconstructing egocentric manipulation in metric 3D is challenging when the physical size of the manipulated object is unknown. While geometric templates provide valuable shape information, their unknown metric scale makes it difficult to recover an object's true size and spatial placement from a single RGB observation. We present Prime-HOI, a unified framework that leverages the interacting hand as a metric reference for reconstructing objects from templates without known physical dimensions. By combining hand-derived metric cues with template-based geometric reasoning, Prime-HOI recovers object scale and placement in a shared metric space. The framework further enables hands and objects to mutually inform their reconstruction, improving hand localization and the consistency of their spatial configurations. This formulation reduces reliance on object-specific size priors and supports scanned, CAD, and generated rigid-object templates. Experiments across egocentric hand--object datasets demonstrate strong metric reconstruction performance and promising generalization to previously unseen object instances within represented categories.
}

\website{https://primerobots.org/project/prime-hoi/}

\begin{document}
\maketitle

\section{Introduction}
\label{sec:intro}

Egocentric videos provide a scalable source of
demonstrations for understanding human-object
interactions (HOI)~\citep{Ego4D,EPICKitchens},
with applications in augmented and virtual reality
(AR/VR) and robot manipulation. In particular,
they can support learning dexterous manipulation
skills and transferring human interactions to
robot hands~\citep{DexMV}. These applications
require reconstructing hands and manipulated
objects in a shared metric 3D space, including
their poses, articulation, and relative spatial
configurations. However, metric reconstruction
becomes particularly challenging when the
manipulated object is previously unseen and
its physical dimensions are unknown. Even when
a geometric template is available, its shape
alone does not determine the object's true
size or camera-space placement.

Existing hand-object reconstruction methods
have explored joint reasoning and interaction
constraints to address the strong coupling
between hands and objects, particularly under
mutual occlusion~\citep{JointTransformer,Hasson19,
Tse22,KeypointTransformer}. Many approaches,
however, rely on object-specific meshes with
known geometry and metric dimensions~\citep{Hasson20,Liu21,ContactOpt}.
Category-level representations~\citep{NOCS}
generalize to new instances of known categories
but require a category-specific canonical space.
These approaches still depend on
object-specific geometry or predefined
category-level canonical representations.

Recent advances have made object geometry
more accessible. CAD-free reconstruction
methods estimate object shape directly
from visual observations~\citep{HOLD,PrakashHOI,IHOI,gSDF,DiffHOI,
HOLDFan}, while image-to-3D generative
models~\citep{SAM3D,TRELLIS} provide
alternative templates from limited
object imagery. However, such geometry
may not have reliable physical dimensions
and can differ from the actual object
in shape or coordinate conventions.
More fundamentally, even with accurate
image-to-template correspondences, a
single RGB observation cannot resolve
the ambiguity between object size and
camera distance: scaling both by the
same factor preserves perspective
projection~\citep{HartleyZisserman}.
Consequently, recovering object pose
relative to a template does not by
itself establish the metric scale
required for egocentric manipulation
reconstruction.

The interacting hand provides an
additional source of metric information.
Hand reconstruction models can estimate
camera-space hand geometry~\citep{WiLoR}, offering a metric depth
reference for the manipulated object.
However, hand joints and object surfaces
generally occupy different depths, so
directly assigning hand depth to the
object is insufficient. The challenge
is therefore to relate hand-derived
metric information to the geometry
recovered in template coordinates,
allowing the object's physical scale
and 3D placement to be determined
without requiring a calibrated template.

To address this challenge, we present
\textbf{Prime-HOI}, a framework for
hand-anchored metric reconstruction
of egocentric manipulation. Prime-HOI
combines template-conditioned object
localization with hand-derived metric
depth information. Object correspondences
and PnP establish the object's pose
in template coordinates, while learned
relationships between hand joints and
object surfaces provide estimates of
object depth in metric space.
By relating these complementary depth
estimates, Prime-HOI recovers the
object's physical scale and places
the reconstructed hands and object
in a shared metric coordinate system.
This formulation reduces reliance
on object-specific size priors and
supports geometric templates without
known physical dimensions.

Since accurate metric reconstruction
depends on both object localization
and hand geometry, we further enable
the two reconstruction streams to
exchange information through
bidirectional hand-object reasoning.
Specifically, we adopt a Mixture of
Transformers (MoT)~\citep{MoT} with
modality-specific hand and object
experts. Hand features provide
additional evidence for object
reconstruction, while object context
facilitates hand refinement.
We refer to this complementary
interaction as \emph{mutual priming}.
It improves the representations
used by both streams while
complementing the explicit
hand-anchored metric scale recovery.

We evaluate Prime-HOI on four egocentric
hand-object datasets: ARCTIC~\citep{ARCTIC}, TACO~\citep{TACO},
HOT3D~\citep{HOT3D}, and HOI4D~\citep{HOI4D}. Our
experiments cover rigid and articulated
objects, different template sources,
and previously unseen physical
instances within represented categories.
Prime-HOI achieves strong metric
reconstruction performance on
established benchmarks and supports
reconstruction with generated
rigid-object templates. Ablation
studies further demonstrate the
importance of hand-anchored scale
recovery for unseen instances and
the benefits of bidirectional
hand-object reasoning.

Our main contributions are:
\begin{itemize}
    \item We propose \textbf{Prime-HOI}, a unified
    framework for metric hand--object reconstruction
    during egocentric manipulation. Through
    bidirectional hand--object reasoning, the
    framework jointly reconstructs hand pose,
    object pose, articulation, and scale from
    monocular RGB observations.

    \item We introduce a hand-anchored metric
    scale recovery mechanism that combines
    hand-conditioned object depth with
    template-space pose estimation, enabling
    metric reconstruction from scanned, CAD,
    and generated rigid-object templates without
    requiring known physical dimensions.
\end{itemize}

\section{Related Work}
\label{sec:related}

\paragraph{Hand-object reconstruction for manipulation.}
Joint hand-object reconstruction methods use contact, temporal continuity, and learned interaction features to handle the occlusions that arise during manipulation~\citep{Hasson19,Hasson20,Liu21,ContactOpt,Cao21,KeypointTransformer}. 
HOISDF~\citep{hoisdf} further leverages global signed distance fields to capture hand-object geometric relationships and constrain joint pose estimation under occlusion.
Many of these methods assume that the exact object mesh is available and registered to the coordinate frame used during training~\citep{HO3D,DexYCB}. This assumption simplifies object localization, but restricts the instances that can be reconstructed. Category-level pose estimation replaces the instance mesh with a canonical representation~\citep{NOCS}, typically without modeling the interacting hand. CAD-free methods instead recover object geometry from images or video~\citep{HOLD,PrakashHOI}, trading the precision of a known mesh for greater flexibility. Recent template-free approaches, such as MagicHOI~\citep{Wang_2025_ICCV}, leverage generative 3D priors and contact constraints to reconstruct partially observed objects during manipulation. MCC-HO~\citep{Wu2026HandHeld} uses estimated 3D hands to disambiguate object location and scale, while retrieval-augmented reconstruction aligns generated object models with visual and 3D evidence~\citep{Wu2026HandHeld}. More recently, WHOLE~\citep{ye2026whole} reconstructs world-space hand and object motion from egocentric videos given object templates, using a generative interaction prior. Our work shares the use of hands as metric references and, like WHOLE, takes a supplied template, but works from a single image: we recover the template's metric pose and scale through hand-conditioned depth and template-space PnP. This makes scale recovery explicit even when the template is approximate and unregistered.

\paragraph{Multi-modal interaction architectures.}
Extending modality-expert designs~\citep{VLMo}, Mixture-of-Transformers (MoT)~\citep{MoT} decouples non-embedding parameters by modality while applying global self-attention over the full token sequence. We instantiate this principle for hand and object streams and do not claim the architecture principle itself as a contribution. Our use of MoT is motivated by the need to couple template-conditioned object localization with hand-conditioned metric depth and hand refinement, rather than by a generic multi-modal fusion objective.

\paragraph{Template-based object pose from correspondences.}
Dense 2D--3D correspondences followed by PnP~\citep{ZebraPose,SurfEmb} or a learned Patch-PnP~\citep{GDRNet} are widely used for object pose estimation on BOP~\citep{BOP}. More recent approaches extend pose estimation to novel objects through reference-based conditioning. MegaPose~\citep{MegaPose} uses rendered views of supplied object models for generalizable pose estimation, while FoundationPose~\citep{FoundationPose} unifies model-based and model-free pose estimation and tracking. OnePose++~\citep{he2022onepose++} instead establishes correspondences to object representations reconstructed from reference images. For articulated objects, ANCSH~\citep{ancsh} introduces articulation-aware canonical coordinate spaces to estimate part poses and joint parameters, while CAPTRA~\citep{captra} extends category-level tracking to both rigid and articulated objects. These approaches demonstrate the effectiveness of geometric representations and template-conditioned localization, but do not directly address metric hand-object reconstruction from monocular RGB with arbitrarily scaled object templates. Prime-HOI builds on correspondence-based localization while exploiting hand-derived metric information to recover object scale, allowing the supplied template to be used without a predefined metric size.

\paragraph{Generated 3D assets for perception.}
Recent image-to-3D models enable the generation of object meshes from limited visual observations~\citep{TRELLIS,SAM3D}, while approaches such as Articulate Anything~\citep{ArticulateAnything}, Real2Code~\citep{Real2Code}, and Artisan~\citep{Artisan} extend asset reconstruction to articulated objects with explicit part structures and joints. However, generated assets often lack reliable metric scale and may exhibit geometric inaccuracies or inconsistent coordinate conventions, making their direct use in metric pose estimation challenging. Unlike methods that focus on asset generation itself, Prime-HOI investigates how such templates can be used for metric hand-object reconstruction through template-conditioned localization and hand-anchored scale estimation.



\section{Methodology}
\label{sec:method}

\begin{figure*}[t]
    \centering
    \includegraphics[width=0.94\textwidth]{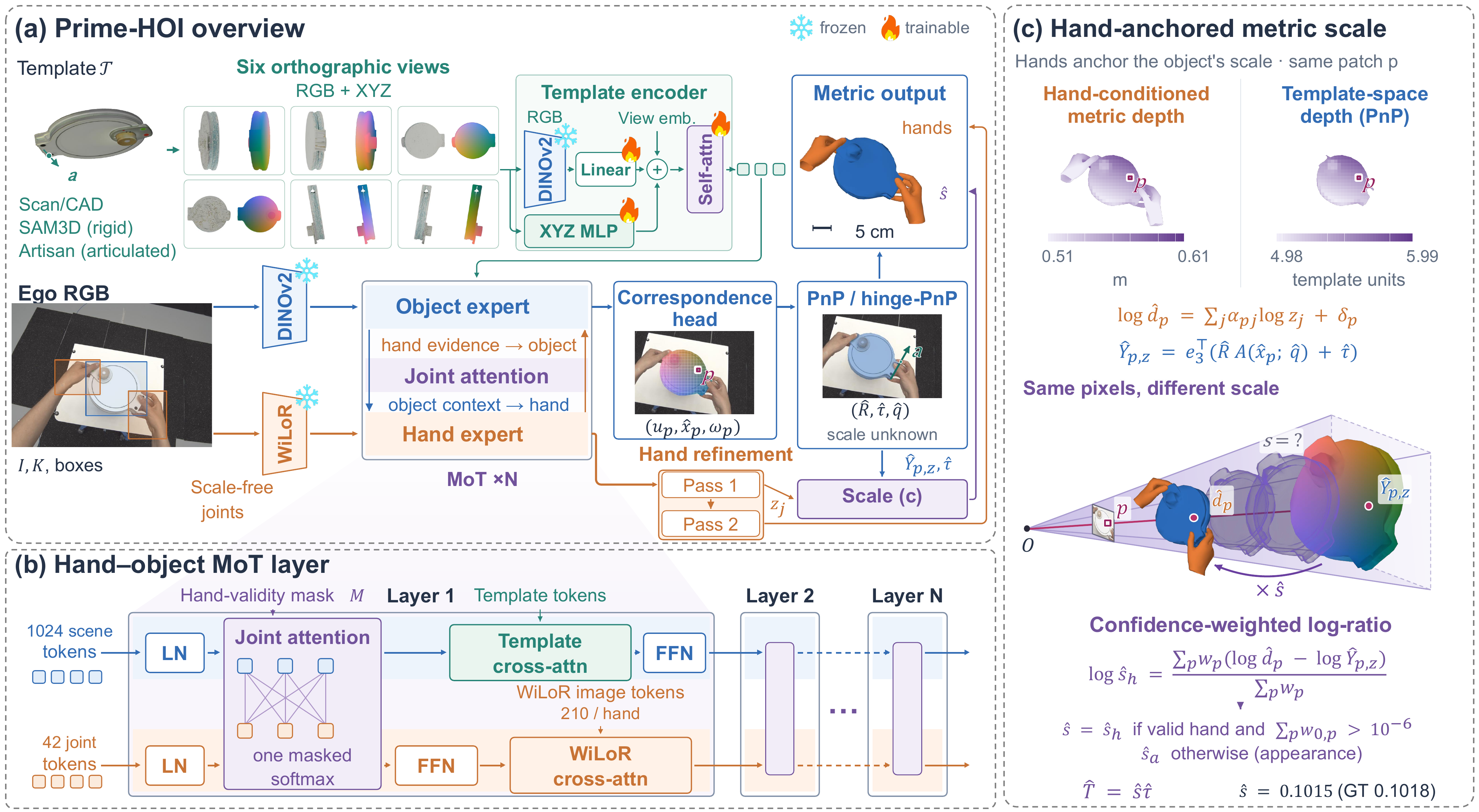}
    \caption{
        \textbf{Overview of Prime-HOI.}
        Prime-HOI recovers metric hand--object
        reconstructions from monocular images and
        object templates without known physical scale.
        Template correspondences estimate object pose
        in template units, while hand-conditioned
        depths provide the metric reference needed
        to recover object scale and translation.
        Bidirectional hand--object reasoning improves
        the representations used by both branches.
    }
    \label{fig:pipeline}
\end{figure*}

\subsection{Problem Formulation}
\label{sec:overview}

Given a monocular RGB image $I$, camera
intrinsics $K$, hand and object bounding boxes,
and an object template $\mathcal{T}$, our goal
is to reconstruct the hands and the manipulated
object in a common metric camera coordinate
system (\cref{fig:pipeline}). The template's physical
scale is unknown.

We represent the object state as
$O=(R,\tau,q,s)$, where $R\in SO(3)$ is
the object rotation, $\tau\in\mathbb{R}^3$
is its translation in template units,
$q\in\mathbb{R}$ denotes articulation,
and $s\in\mathbb{R}^+$ converts template
units to meters. For articulated objects,
the template specifies a moving part,
hinge axis $\mathbf{a}$, and pivot
$\mathbf{p}$. A template point
$\mathbf{x}$ is transformed into metric
camera coordinates by
\begin{equation}
    \mathbf{x}_c
    =
    s\big(RA(\mathbf{x};q)+\tau\big),
    \label{eq:model}
\end{equation}
where $A(\mathbf{x};q)$ applies the
hinge articulation and reduces to the
identity for rigid objects.

\paragraph{The missing metric scale.}
Given image-to-template correspondences,
object rotation, articulation, and
translation can be estimated in template
units. However, the physical scale $s$
remains ambiguous: under perspective
projection, scaling both object size and
camera-space translation by the same
factor leaves the image unchanged
\citep{HartleyZisserman}.
Thus, even an accurate template-space
pose does not determine the object's
physical size or metric placement. Prime-HOI addresses this ambiguity
using the interacting hand as a metric
depth reference. We estimate object
pose from template correspondences,
then recover its physical scale by
relating hand-conditioned object depths
to the corresponding depths in template
units. Bidirectional hand--object
reasoning supports both estimations
through shared visual and geometric
context. The resulting framework
separates geometric localization
from metric scale recovery.

\subsection{Template-Space Object Localization}
\label{sec:localization}

We first recover the object's pose
relative to its supplied template.
This provides the geometric information
needed for metric reconstruction
without requiring the template's
physical dimensions.

\paragraph{Template representation.}
\label{sec:templates}

\begin{figure}[!t]
    \centering
    \includegraphics[width=0.93\linewidth,height=0.55\textheight,keepaspectratio]{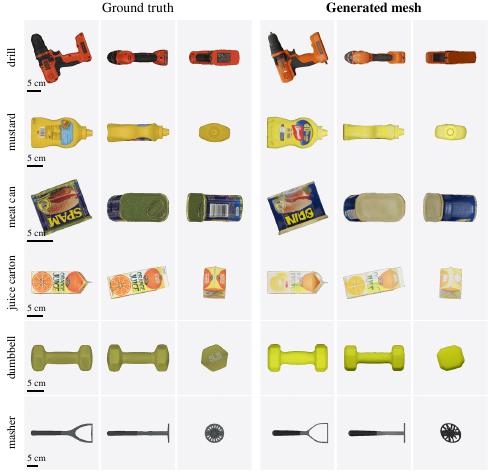}
    \caption{
        \textbf{Ground-truth and generated templates.}
        Reference meshes and generated rigid-object
        templates shown from three viewpoints.
        Generated templates preserve approximate
        geometry and appearance while exhibiting
        local differences. Scale bars indicate
        5\,cm.
    }
    \label{fig:template_comparison}
\end{figure}

The template $\mathcal{T}$ can be a
scanned mesh, a CAD model, or a mesh
generated from an object image using
SAM3D~\citep{SAM3D} (\cref{fig:template_comparison}). All templates
are normalized to a common size,
so their physical dimensions are
represented by the unknown scale $s$.

We render each template orthographically
from six axis-aligned directions,
$\pm x$, $\pm y$, and $\pm z$,
retaining both appearance and
template-space coordinates.
The rendered views are encoded
using a frozen DINOv2
ViT-L/14~\citep{oquab2023dinov2,ViT}.
Each template token combines its
visual feature, 3D coordinate embedding,
and view embedding. A self-attention
block aggregates features across views.

This representation allows different
template sources to be processed by
the same localization network.
For articulated objects, we primarily
use scanned or CAD templates, and
additionally evaluate generated
templates constructed using
Artisan~\citep{Artisan}. Their
registration and structure processing
are detailed in the supplementary
material.

\paragraph{Object correspondences and pose.}

A frozen DINOv2 encoder extracts
$1024$ image tokens, which are
projected to a feature width of
$256$. These features are processed
together with hand representations
through the bidirectional reasoning
module described in \cref{sec:mot}.
The resulting object features attend
to the template tokens to establish
image-to-template correspondences.

For each image patch $p$, a
correspondence head predicts a
soft assignment $\pi_{pk}$ to
template surface points
$\mathbf{x}_k$, renormalized as $\tilde\pi_{pk}$ within the
neighborhood $\mathcal{N}_p$ of the most likely point,
and a local 3D residual $\Delta\mathbf{x}_p$:
\begin{equation}
    \hat{\mathbf{x}}_p
    =
    \sum_{k\in\mathcal{N}_p} \tilde\pi_{pk}\mathbf{x}_k
    +
    \Delta\mathbf{x}_p.
    \label{eq:correspondence}
\end{equation}

The network also predicts foreground
confidence and correspondence
uncertainty. Pairing each predicted
template coordinate with its image
location $\mathbf{u}_p$ yields
weighted 2D--3D correspondences:
\begin{equation}
    \mathcal{C}
    =
    \left\{
    (\mathbf{u}_p,\hat{\mathbf{x}}_p,\omega_p)
    \right\}_{p\in\mathcal{P}},
    \label{eq:correspondences}
\end{equation}
where $\omega_p$ denotes correspondence
confidence.

A robust PnP solver, made differentiable
by a Gauss--Newton step at its detached
optimum~\citep{EProPnP,BPnP}, estimates
\begin{equation}
    (\hat R,\hat\tau,\hat q)
    =
    \operatorname{PnP}
    (\mathcal{C},\mathcal{T};K).
    \label{eq:pnp}
\end{equation}

For articulated objects, the supplied
hinge axis and pivot constrain the
moving part during pose estimation.
The recovered pose explains the
object's image projection, but its
translation $\hat\tau$ remains
expressed in template units.
Recovering the metric object pose
therefore requires estimating $s$.

\subsection{Hand-Anchored Metric Scale Recovery}
\label{sec:scale}

We recover the missing metric scale
by combining the template-space
object pose with metric depth
information from the interacting
hand. A frozen WiLoR~\citep{WiLoR}
model initializes the hand geometry,
which is further refined by our
joint reconstruction network.
The resulting hand-joint depths
provide metric references for
estimating object surface depth.

\paragraph{Hand-conditioned object depth.}

Let $\mathbf{f}_p^o$ denote the
feature of object patch $p$ and
$\mathbf{f}_j^h$ the feature of
hand joint $j$. We learn an
association between each object
patch and the valid hand joints:
\begin{equation}
    \alpha_{pj}
    =
    \operatorname{Softmax}_{
    j\in\mathcal{J}_{\mathrm{valid}}}
    \left(
    \frac{
    (W_q\mathbf{f}_p^o)^\top
    (W_k\mathbf{f}_j^h)
    }{\sqrt{D}}
    \right).
    \label{eq:hand_depth_attention}
\end{equation}

Given the metric camera-space depth
$z_j$ of hand joint $j$, the
object-patch depth is predicted as
\begin{equation}
    \log\hat d_p
    =
    \sum_{j\in\mathcal{J}_{\mathrm{valid}}}
    \alpha_{pj}\log z_j
    +
    \delta_p,
    \qquad
    \sum_j\alpha_{pj}=1.
    \label{eq:hand_depth}
\end{equation}

The attention-weighted hand depths
supply an explicit metric reference,
while the learned residual
$\delta_p$ accounts for the
depth difference between the hand
and object surface. This avoids
assuming that the associated
hand joints and object patches
share the same depth or are
necessarily in direct contact.

Importantly, object appearance
and interaction features determine
the patch-to-joint associations
and depth corrections, whereas
the absolute metric information
enters through the hand-joint
depths $z_j$.

\paragraph{From object depth to metric scale.}

The template-space pose recovered
in \cref{sec:localization} provides
the corresponding object-patch
depth in template units:
\begin{equation}
    \hat Y_{p,z}
    =
    \mathbf{e}_3^\top
    \left(
    \hat R
    A(\hat{\mathbf{x}}_p;\hat q)
    +
    \hat\tau
    \right).
    \label{eq:template_depth}
\end{equation}

The two depth estimates describe
the same object surface but in
different units: $\hat d_p$
is in meters, whereas
$\hat Y_{p,z}$ is in template
units. Their ratio therefore
provides a scale observation,
$\hat s_p=\hat d_p/\hat Y_{p,z}$.

To reduce sensitivity to unreliable
patches, we aggregate these
observations in log space:
\begin{equation}
    \log\hat s_h
    =
    \frac{
    \sum_{p\in\mathcal{P}}
    w_p
    \left(
    \log\hat d_p
    -
    \log\hat Y_{p,z}
    \right)
    }{
    \sum_{p\in\mathcal{P}}w_p
    }.
    \label{eq:hand_scale}
\end{equation}

The aggregation weights combine
foreground confidence,
correspondence support, and
depth uncertainty:
\begin{equation}
\begin{aligned}
    w_{0,p}
    &=
    \sigma(fg_p)m_p
    \mathbb{I}[\hat Y_{p,z}>10^{-3}],\\
    w_p
    &=
    w_{0,p}b_p^{-2},
\end{aligned}
\label{eq:scale_weights}
\end{equation}
where $m_p$ is the local
correspondence neighborhood mass
and $b_p$ denotes predicted
depth uncertainty.

When valid hand geometry and
sufficient correspondence support
are available, the hand-conditioned
scale $\hat s_h$ is used.
Otherwise, an independently
predicted appearance-based scale
provides a fallback. The selected
scale $\hat s$ converts the
template-space translation into
metric translation:
\begin{equation}
    \hat T=\hat s\hat\tau.
    \label{eq:metric_translation}
\end{equation}

The scale is thus recovered by
relating hand-referenced metric
depth to template-space geometry,
rather than relying solely on
an object's learned appearance
or a metrically calibrated template.
This allows the same reconstruction
procedure to operate on different
object instances and template sources
without requiring their physical
dimensions as input.

\subsection{Mutual Priming for Joint Reconstruction}
\label{sec:mot}

Hand-anchored scale recovery relies
on accurate hand geometry and
object correspondences. We therefore
allow the two reconstruction streams
to exchange information before
their prediction heads. We adopt a hand--object Mixture
of Transformers (MoT)~\citep{MoT},
with separate hand and object
experts. The object stream
receives the image features
described in \cref{sec:localization}.
The hand stream is initialized
from WiLoR predictions, using
one token per hand joint.
Each token combines a learned
joint/side embedding, projected
image-position encoding, and
six-dimensional geometric embedding.
WiLoR image tokens are retained
as additional evidence for
hand refinement.

\paragraph{Bidirectional feature exchange.}

The two experts use independent
normalization and query, key,
and value projections, but
exchange information through
joint self-attention over the
concatenated hand and object
tokens.

Let $\mathbf{V}_h^\ell$ and $\mathbf{V}_o^\ell$
denote the projected value features of the hand
and object streams at layer $\ell$, respectively.
Their joint-attention outputs,
$\mathbf{Y}_h^\ell$ and $\mathbf{Y}_o^\ell$,
are given by
\begin{equation}
\begin{aligned}
    \mathbf{Y}_h^\ell
    &=
    \mathbf{A}_{hh}^\ell\mathbf{V}_h^\ell
    +
    \mathbf{A}_{ho}^\ell\mathbf{V}_o^\ell,\\
    \mathbf{Y}_o^\ell
    &=
    \mathbf{A}_{oh}^\ell\mathbf{V}_h^\ell
    +
    \mathbf{A}_{oo}^\ell\mathbf{V}_o^\ell.
\end{aligned}
\label{eq:bidirectional_attention}
\end{equation}

Here, $\mathbf{A}_{oh}^\ell$
allows object queries to use
hand features, while
$\mathbf{A}_{ho}^\ell$
allows hand queries to access
object context. The outputs
are processed by separate
output projections and
feed-forward networks.
The object stream additionally
attends to template features
for correspondence estimation,
while the hand stream attends
to WiLoR image features for
hand refinement.

This joint attention improves
the representations used for
both hand and object estimation.
It is complementary to the
explicit scale-recovery pathway:
feature exchange supports
joint reasoning, while the
metric reference itself is
introduced through the
hand-joint depths in
\cref{sec:scale}.
The complete network procedure
is provided in the supplementary
material.

\subsection{Training Strategy}
\label{sec:training}

We train Prime-HOI in three stages.
Stage 1 learns template-space
object localization and
hand-conditioned scale recovery
using ground-truth hand annotations.
Stage 2 introduces WiLoR-based
hand initialization and trainable
hand refinement on exocentric
interaction data. Stage 3 jointly
adapts the full model on
egocentric manipulation data.

The objective supervises template
correspondences, object geometry,
metric depth and scale, hand pose,
and hand--object interaction
consistency. Detailed loss
formulations and implementation
settings are provided in the
supplementary material.

\section{Experiments}
\label{sec:exp}

\subsection{Setup}
\label{sec:exp-setup}

\paragraph{Datasets and splits.}
We train on ARCTIC~\citep{ARCTIC}, TACO~\citep{TACO},
HOT3D~\citep{HOT3D}, HOI4D~\citep{HOI4D}, and
DexYCB~\citep{DexYCB}, covering rigid and articulated
objects, egocentric and exocentric views, and diverse
manipulations. DexYCB is excluded from our egocentric evaluation
due to its third-person viewpoints.
The training pool contains $390$ physical objects.
We separate seen objects (held-out motions), unseen
validation, and unseen test objects; unseen instances
belong to categories represented in training.
We audit image, frame, recording (including alternative
viewpoints), and physical-object overlap against all
training pools, excluding overlapping recordings from
clean evaluation and all test objects from training.

\paragraph{Protocols and model selection.}
The unified protocol evaluates fixed clean frame lists across
datasets using median ADD-S~\citep{PoseCNN} (mm), ADD-S10 (threshold: $10\%$
of object diameter), rotation and scale errors, hand error,
and contact deviation (CDev), with $1{,}000$ area-uniform
surface samples per object. For generated templates, we also
report errors against the real object surface to account for
shape mismatch. ARCTIC is evaluated with the official metrics
(MPJPE, MRRPE, CDev, MDev, AAE, SR, and ACC) on p2 validation
(egocentric, s05) and the held-out official test set.
Crops use the ground-truth object box and hand boxes derived
from ground-truth joints; the ARCTIC official test submission
uses detected boxes only. With detected hand boxes, unseen
ADD-S10 changes from $68.6\%$ to $65.5\%$; with detected object
boxes as well it is $49.5\%$, limited by object detection on
TACO (Supp.).
The final checkpoint is selected by median predicted-scale
ADD-S on unseen rigid validation objects; the same epoch-8 checkpoint
($4$M Stage-3 samples) is used throughout; unseen-object results
are reported on the test split.

We distinguish motion generalization (seen objects, new motions),
template-source robustness (paired GT/generated templates on
identical frames), and unseen-instance transfer (new physical
objects within training categories). We do not evaluate unseen
categories or claim open-world generalization.

\subsection{Quantitative Comparisons}
\label{sec:exp-main}

\paragraph{ARCTIC.}
\Cref{tab:arctic} reports p2 validation and official test
results. Prime-HOI improves the previous metric-wise best
on eight of nine official-test metrics, including MPJPE
($15.72$ to $13.50$\,mm), CDev ($32.56$ to $24.60$\,mm),
and SR ($74.07\%$ to $93.75\%$). AAE remains the
exception at $5.33^\circ$.

\begin{table*}[t]
  \centering
  \footnotesize
  \setlength{\tabcolsep}{9.5pt}
  \renewcommand{\arraystretch}{1.0}

  \resizebox{\textwidth}{!}{%
  \begin{tabular}{@{}l*{8}{c}@{}}
    \toprule
    Method
    & MPJPE$\downarrow$
    & MRRPE$_{r/l}\downarrow$
    & MRRPE$_{r/o}\downarrow$
    & CDev$\downarrow$
    & MDev$\downarrow$
    & AAE$\downarrow$
    & SR$\uparrow$
    & ACC$_{h/o}\downarrow$ \\
    \midrule

    \multicolumn{9}{@{}l}{\textit{p2 validation}} \\
    \addlinespace[2pt]

    ArcticNet-SF~\citep{ARCTIC}
      & 22.9 & 33.9 & 36.8 & 44.1
      & 11.8 & 8.0 & 59.0 & 6.3\,/\,11.3 \\

    JointTransformer~\citep{JointTransformer}
      & 20.0 & 34.0 & 29.9 & 35.0
      & 10.4 & 4.9 & 76.2 & 6.9\,/\,10.1 \\

    HOPformer~\citep{bansal2026hopformer}
      & 16.1 & 31.1 & 29.4 & 31.9
      & 7.3 & 5.0 & 82.4 & \textbf{4.8}\,/\,6.2 \\

    \textbf{Ours}
      & \textbf{14.30}
      & \textbf{23.63}
      & \textbf{20.46}
      & \textbf{19.99}
      & \textbf{6.11}
      & \textbf{3.43}
      & \textbf{95.26}
      & 4.87\,/\,\textbf{5.53} \\

    \midrule

    \multicolumn{9}{@{}l}{
      \textit{Official test leaderboard}
    } \\
    \addlinespace[2pt]

    JointTransformer~\citep{JointTransformer}
      & 16.33 & 26.07 & 26.22 & 32.56
      & 11.34 & \textbf{4.44} & 74.07
      & 5.52\,/\,8.68 \\

    AmbiguousHands (leaderboard)
      & 15.72 & 23.88 & 26.93 & 34.55
      & 9.85 & 4.74 & 73.19
      & 4.00\,/\,7.34 \\

    \textbf{Ours}
      & \textbf{13.50}
      & \textbf{22.97}
      & \textbf{24.29}
      & \textbf{24.60}
      & \textbf{6.89}
      & 5.33
      & \textbf{93.75}
      & \textbf{3.97\,/\,6.65} \\

    \bottomrule
  \end{tabular}
  }%

  \caption{
    \textbf{Quantitative comparison on ARCTIC.}
    We report results on the p2 validation split and the official
    test leaderboard. Validation baselines are published results
    trained on ARCTIC only; Prime-HOI is trained on the five-dataset pool and uses ground-truth boxes on validation and detected boxes on the test set. Best results within each
    split are in bold.
  }
  \label{tab:arctic}
\end{table*}

\paragraph{Comparison on unseen objects.}
\Cref{tab:unified} (top) compares methods on the same
$7{,}018$ unseen-test frames. MegaPose~\citep{MegaPose},
FoundationPose~\citep{FoundationPose} with MoGe-2~\citep{MoGe2}
depth, and HOPformer~\citep{bansal2026hopformer} retrained on
our training pool all receive the metric ground-truth mesh.
Prime-HOI receives only the unscaled template and reaches
$68.6\%$ ADD-S10 ($65.5\%$ with detected hand boxes, as for FP
and HORT), against $37.8\%$ for HOPformer, $32.9\%$ for the
template-free HORT~\citep{HORT}, and below $30\%$ for MegaPose
and FoundationPose with WiLoR-scaled depth; the paired $95\%$ intervals of these gaps
exclude zero.
Scaling the FoundationPose depth with our refined hands
raises it from $27.3\%$ to $48.0\%$ with the same per-video
scaling ($52.6\%$ per frame), so the hand anchor is
useful outside our model, and ground-truth depth scale
raises it to $74.2\%$: FoundationPose fails mainly on metric
depth. Per-dataset results are in the supplement; HOPformer has
higher ADD-S10 on HOI4D, as do the pose estimators on HOT3D.

\paragraph{Template robustness and articulation.}
As shown in \cref{tab:unified} (bottom), Prime-HOI achieves
$8.2$ and $16.6$\,mm ADD-S on seen and unseen rigid
objects, respectively. On the $1{,}897$ unseen test frames
with both template sources, generated meshes achieve
$18.0$\,mm ADD-S, compared with $20.5$\,mm using
GT templates (not significant), with a higher median
rotation error ($33.1^\circ$ vs.\ $17.8^\circ$).
The generated meshes have a median symmetric Chamfer
distance of $1.7\%$ of object diameter, with
$19.0$\,mm ADD-S measured against the real surface.
For articulated objects, CAD templates achieve
$14.2$\,mm on unseen instances, while generated
templates degrade to $34.8$\,mm due to imperfect
geometry and joint axes. As these generated assets
also require registration and structure transfer,
we limit our articulated reconstruction claims
to CAD-based localization.

\begin{table}[t]
  \centering
  \small
  \setlength{\tabcolsep}{3pt}
  \begin{tabular*}{0.85\columnwidth}{@{\extracolsep{\fill}}@{}llcc@{}}
    \toprule
    Method (unseen test)
    & Object input
    & ADD-S10$\uparrow$
    & ADD-S$\downarrow$ \\
    \midrule
    MegaPose~\citep{MegaPose}
      & metric mesh & 29.2 & 49.1 \\
    FP~\citep{FoundationPose} + MoGe-2~\citep{MoGe2}
      & metric mesh & 27.3 & 50.8 \\
    \quad our hands, per frame
      & metric mesh & 52.6 & 22.5 \\
    HOPformer~\citep{bansal2026hopformer}$^\dagger$
      & metric mesh & 37.8 & 31.1 \\
    HORT~\citep{HORT}
      & none & 32.9 & 35.6 \\
    \textbf{Ours}
      & unscaled template & \textbf{68.6} (65.5) & \textbf{16.6} (18.0) \\
    \addlinespace[2pt]
    \textit{FP, GT depth scale (oracle)}
      & \textit{metric mesh} & \textit{74.2} & \textit{10.0} \\
    \bottomrule
  \end{tabular*}

  \vspace{2pt}

  \begin{tabular*}{0.85\columnwidth}{@{\extracolsep{\fill}}@{}l r ccccc@{}}
    \toprule
    Set (ego)
    & $n$
    & ADD-S$\downarrow$
    & rot.$\downarrow$
    & scale \%$\downarrow$
    & hand$\downarrow$
    & CDev$\downarrow$ \\
    \midrule
    seen, GT tmpl.
      & 11{,}137 & 8.2 & 3.8 & 1.8 & 16.3 & 14.8 \\
    unseen test, GT tmpl.
      & 7{,}018 & 16.6 & 12.8 & 5.7 & 18.4 & 25.3 \\
    \quad paired subset
      & 1{,}897 & 20.5 & 17.8 & 8.3 & 16.2 & 33.0 \\
    unseen test, gen.\ tmpl.
      & 1{,}897 & 18.0 & 33.1 & 6.0 & 15.5 & 32.0 \\
    \midrule
    seen art., CAD
      & 3{,}230 & 12.7 & 5.7 & 2.1 & 19.9 & 28.9 \\
    unseen test art., CAD
      & 726 & 14.2 & 4.9 & 4.5 & 18.0 & 31.6 \\
    unseen test art., gen.
      & 157 & 34.8 & 42.9 & 18.9 & 20.2 & 64.9 \\
    \bottomrule
  \end{tabular*}

  \caption{
  \textbf{Unified egocentric evaluation.}
  \emph{Top:} unseen-test rigid objects (ADD-S10 in \%, median ADD-S
  in mm); FP: FoundationPose; $^\dagger$retrained on our data;
  (\,$\cdot$\,): detected hand boxes, as in the FP and HORT rows.
  \emph{Bottom:} Prime-HOI per set ($n$ frames): median ADD-S (mm),
  rotation ($^\circ$), scale (\%), hand (mm), CDev (mm); the paired
  subset uses GT templates on the generated-template frames.
  }
  \label{tab:unified}
\end{table}

\paragraph{Coordinate-frame sensitivity.}
Generated rigid templates from TACO, HOT3D, and DexYCB
retain their native frames at inference, with offline
alignment used only for supervision. In contrast,
HOI4D rigid and generated articulated templates
use oracle-aligned orientations. On the unseen-test
TACO/HOT3D generated-template subset, random axis-aligned
frame changes leave ADD-S10 essentially unchanged
($67.2\%\rightarrow67.3\%$; 95\% CI for the change:
$[-5.8,6.2]$ points), and do not increase the rate of
rotation errors above $30^\circ$ on unseen GT templates
($31.4\%\rightarrow30.1\%$). Nevertheless, they reduce
GT-template ADD-S10 from $68.6\%$ to $66.1\%$
(95\% CI: $[-4.7,-0.3]$ points).

\subsection{Qualitative Comparisons}
\label{sec:exp-qual}

\begin{figure}[!htbp]
  \centering
  \includegraphics[width=0.93\linewidth]{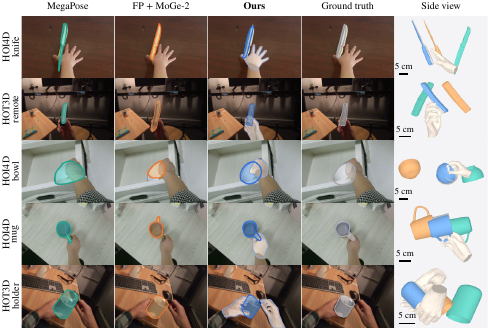}

\caption{
\textbf{Qualitative comparison on HOI4D and HOT3D.}
Baselines use GT metric meshes, while Prime-HOI uses
unscaled templates. Side views compare metric placement
with ground truth (gray). Scale bars indicate 5\,cm.
}

  \label{fig:qualitative}
\end{figure}

\begin{figure}[!htbp]
  \centering
  \includegraphics[width=0.93\linewidth]{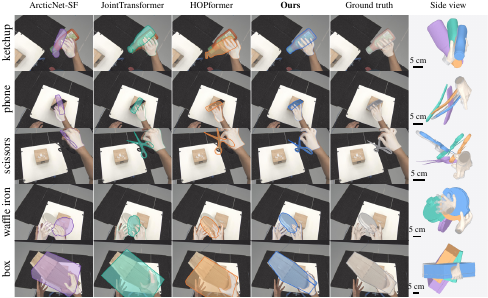}
  \caption{\textbf{Qualitative hand--object reconstruction on ARCTIC.}
  We compare Prime-HOI with ArcticNet-SF,
  JointTransformer, and HOPformer.
  RGB overlays show predicted reconstructions; side views
  compare 3D hand--object placement with ground truth (gray).
  Scale bars indicate 5\,cm.}
  \label{fig:qualitative_arti}
\end{figure}

\begin{figure}[!htbp]
  \centering
  \includegraphics[width=0.93\linewidth]{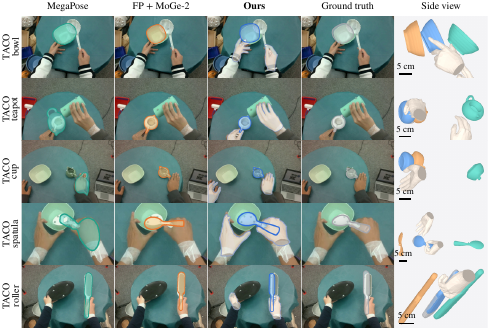}
  \caption{\textbf{Qualitative rigid-object reconstruction on TACO.}
  We compare Prime-HOI with MegaPose~\citep{MegaPose} and
  FoundationPose~\citep{FoundationPose} + MoGe-2~\citep{MoGe2}.
  RGB overlays show predicted reconstructions. Prime-HOI
  uses generated templates; side views compare metric placement
  with ground truth (gray).
  Scale bars indicate 5\,cm.}
  \label{fig:qualitative_rigid}
\end{figure}

\Cref{fig:qualitative,fig:qualitative_arti,fig:qualitative_rigid}
show qualitative results on HOI4D/HOT3D, ARCTIC, and
TACO, respectively. The side views compare the recovered
metric placement and hand--object configuration with ground
truth, which is hard to judge from RGB overlays alone.
Temporal visualizations are in the supplement.

\subsection{Ablation Studies}
\label{sec:exp-ablations}

\begin{table}[t]
    \centering
    \footnotesize
    \setlength{\tabcolsep}{3pt}
    \renewcommand{\arraystretch}{1.0}
    \begin{tabular*}{0.85\columnwidth}{@{\extracolsep{\fill}}@{}lccccc@{}}
        \toprule
        & \multicolumn{3}{c}{Rigid}
        & \multicolumn{2}{c}{Articulated} \\
        \cmidrule(lr){2-4}
        \cmidrule(l){5-6}
        Variant
        & Seen & Unseen test & Gen.\ test
        & Seen & Unseen test \\
        \midrule
        Full
        & 8.2 & \textbf{16.6} & \textbf{18.0}
        & 12.7 & \textbf{14.2} \\
        w/o Bidirectional
        & 9.4 & 21.1 & 19.5
        & 13.3 & 28.2 \\
        w/o Hand Anchor
        & \textbf{6.4} & 34.4 & 25.3
        & \textbf{11.7} & 36.1 \\
        w/o Hinge-PnP
        & 8.0 & 18.4 & 22.1
        & 28.5 & 18.3 \\
        \bottomrule
    \end{tabular*}
    \caption{
        \textbf{Stage-3 object ablations.}
        Each variant is retrained once from Stage~1.
        Median ADD-S (mm, $\downarrow$).
        Unseen columns are reported on the test split.
        Gen.\ denotes unseen rigid objects
        with generated templates.
    }
    \label{tab:full_ablation}
\end{table}

\begin{table}[t]
    \centering
    \footnotesize
    \setlength{\tabcolsep}{3pt}
    \renewcommand{\arraystretch}{1.0}
    \begin{tabular*}{0.85\columnwidth}{@{\extracolsep{\fill}}@{}llccc@{}}
        \toprule
        Set & Variant
        & Hand$\downarrow$
        & Root depth$\downarrow$
        & CDev$\downarrow$ \\
        \midrule
        Seen rigid
        & WiLoR init.
        & 46.8 & -- & 44.0 \\
        & w/o Bidir.
        & 18.8 & 15.3 & 16.2 \\
        & Full
        & \textbf{16.3} & \textbf{12.0} & \textbf{14.8} \\
        \addlinespace[2pt]

        Unseen rigid
        & WiLoR init.
        & 69.5 & -- & 77.2 \\
        & w/o Bidir.
        & 32.3 & 26.5 & 31.5 \\
        & Full
        & \textbf{18.4} & \textbf{13.2} & \textbf{25.3} \\
        \addlinespace[2pt]

        Seen art.
        & WiLoR init.
        & 75.9 & -- & 92.5 \\
        & w/o Bidir.
        & 26.1 & 19.1 & 31.5 \\
        & Full
        & \textbf{19.9} & \textbf{13.9} & \textbf{28.9} \\
        \addlinespace[2pt]

        Unseen art.
        & WiLoR init.
        & 77.5 & -- & 127.0 \\
        & w/o Bidir.
        & 44.2 & 40.9 & 40.7 \\
        & Full
        & \textbf{18.0} & \textbf{13.0} & \textbf{31.6} \\
        \bottomrule
    \end{tabular*}
    \caption{
        \textbf{Stage-3 hand results.}
        Frozen WiLoR initialization, the retrained variant without
        bidirectional attention, and the full model.
        Unseen rows are reported on the test split.
        Median absolute hand, root-depth, and contact errors
        (mm, $\downarrow$). CDev for WiLoR pairs its hands with the
        full model's object prediction.
    }
    \label{tab:ablation_hand}
\end{table}

\paragraph{Full-training component ablations.}
We independently retrain three variants from Stage 1 through
all three stages, removing bidirectional attention,
hand-anchored scale recovery, or hinge-aware PnP.
\Cref{tab:full_ablation,tab:ablation_hand} report object and
hand results on Stage-3 egocentric evaluation.

\paragraph{Bidirectional hand--object reasoning.}
Removing cross-stream attention mainly degrades the hand
(\cref{tab:ablation_hand}). Absolute hand error increases by
$2.5$ and $13.9$\,mm on seen and unseen rigid objects, and by
$6.2$ and $26.2$\,mm on seen and unseen articulated objects.
Root-depth error and contact deviation are higher on all four
sets, indicating that object context helps localize the hand
and keeps hand--object configurations consistent.
On the object side (\cref{tab:full_ablation}), ADD-S increases
from $8.2$ to $9.4$\,mm on seen rigid objects, from $16.6$ to
$21.1$\,mm on unseen rigid objects, and from $14.2$ to
$28.2$\,mm on unseen articulated objects. Both unseen
degradations are significant under the paired video bootstrap.
With generated rigid templates, ADD-S increases from $18.0$ to
$19.5$\,mm, although this difference is not significant.
The hand-conditioned depth and scale pathways remain active in
this ablation, so the hand still informs the object. The two
directions are nevertheless coupled: object context refines the
hand, and the refined hand is a more reliable metric anchor.

\paragraph{Hand-anchored scale.}
Removing hand-anchored scale recovery substantially degrades
generalization to unseen objects. Rigid-object ADD-S increases
from $16.6$ to $34.4$\,mm, and from $18.0$ to $25.3$\,mm with
generated templates; unseen articulated objects increase from
$14.2$ to $36.1$\,mm.
On seen objects the variant is slightly better ($6.4$ vs.\
$8.2$\,mm rigid, $11.7$ vs.\ $12.7$\,mm articulated): its
appearance-based scale error is $0.5\%$ on seen objects but
$10.3\%$ on unseen ones, so appearance memorizes familiar
object sizes but fails to generalize.
The learned readout also matters: with the same refined hands
and PnP pose, using the median hand-joint depth as the object
depth lowers unseen ADD-S10 from $68.6\%$ to $38.9\%$, close to
appearance-based scale ($34.6\%$; Supp.).

\paragraph{Hinge-aware PnP.}
Removing hinge-aware PnP degrades
articulated-object reconstruction. ADD-S increases
from $12.7$ to $28.5$\,mm on seen instances.
On unseen instances the median ADD-S changes less
($14.2$ to $18.3$\,mm), but ADD-S10 drops from
$93.4\%$ to $75.6\%$ and the rotation error rises
from $4.9^\circ$ to $11.4^\circ$.
This highlights the importance of explicitly
modeling the joint structure when estimating
the pose of articulated objects.

\FloatBarrier
\section{Conclusion}
\label{sec:conclusion}

We presented Prime-HOI for reconstructing egocentric manipulation in a common metric frame. The method connects generative object geometry with interaction-based metric constraints: templates condition correspondence-based object localization, while modality-specific hand and object MoT experts support object scale and depth estimation and refinement of the occluded hand through joint attention. This formulation allows approximate rigid geometry to be used without first registering and rescaling every generated mesh. Experiments demonstrate strong performance on the ARCTIC official test set and comparable ADD-S with generated rigid templates in paired evaluations, at a higher rotation error. We also observe preliminary generalization to unseen instances of represented categories.

\section{LLM Usage Statement}

We used Claude and ChatGPT, through their chat and coding-agent interfaces, to assist with manuscript editing and proofreading, with writing and debugging code, and with running training and evaluation scripts and checking reported numbers against experiment logs. Generative models are also part of the method's inputs, as described in the paper: SAM3D~\citep{SAM3D} generates rigid-object templates and an LLM-based agent pipeline~\citep{Artisan} generates articulated templates. The research ideas, method and experimental design, and scientific conclusions originate from the authors. The authors reviewed and validated all AI-assisted outputs and take full responsibility for the work.

\clearpage
\bibliographystyle{plainnat}
\bibliography{references}

@inproceedings{Hasson19,
  author    = {Hasson, Yana and Varol, G{\"u}l and Tzionas, Dimitrios and Kalevatykh, Igor and Black, Michael J. and Laptev, Ivan and Schmid, Cordelia},
  title     = {Learning Joint Reconstruction of Hands and Manipulated Objects},
  booktitle = {CVPR},
  year      = {2019}
}

@inproceedings{bansal2026hopformer,
  title     = {Towards in-the-wild Egocentric {3D} Hand-Object Pose Estimation},
  author    = {Bansal, Siddhant and Zhu, Zhifan and Tripathi, Shashank and Zhao, Jiahe and Black, Michael J. and Damen, Dima},
  booktitle = {ECCV},
  year      = {2026}
}

@inproceedings{JointTransformer,
  author    = {Fan, Zicong and Ohkawa, Takehiko and Yang, Linlin and Lin, Nie and Zhou, Zhishan and Zhou, Shihao and Liang, Jiajun and Gao, Zhong and Zhang, Xuanyang and Zhang, Xue and Li, Fei and Liu, Zheng and Lu, Feng and Abou Zeid, Karim and Leibe, Bastian and On, Jeongwan and Baek, Seungryul and Prakash, Aditya and Gupta, Saurabh and He, Kun and Sato, Yoichi and Hilliges, Otmar and Chang, Hyung Jin and Yao, Angela},
  title     = {Benchmarks and Challenges in Pose Estimation for Egocentric Hand Interactions with Objects},
  booktitle = {ECCV},
  year      = {2024}
}

@inproceedings{NOCS,
  author    = {Wang, He and Sridhar, Srinath and Huang, Jingwei and Valentin, Julien and Song, Shuran and Guibas, Leonidas J.},
  title     = {Normalized Object Coordinate Space for Category-Level {6D} Object Pose and Size Estimation},
  booktitle = {CVPR},
  year      = {2019}
}

@inproceedings{WiLoR,
  author    = {Potamias, Rolandos Alexandros and Zhang, Jinglei and Deng, Jiankang and Zafeiriou, Stefanos},
  title     = {{WiLoR}: End-to-End {3D} Hand Localization and Reconstruction In-the-Wild},
  booktitle = {CVPR},
  year      = {2025}
}

@article{oquab2023dinov2,
  author    = {Oquab, Maxime and Darcet, Timoth{\'e}e and Moutakanni, Th{\'e}o and Vo, Huy V. and Szafraniec, Marc and Khalidov, Vasil and Fernandez, Pierre and Haziza, Daniel and Massa, Francisco and El-Nouby, Alaaeldin and Assran, Mido and Ballas, Nicolas and Galuba, Wojciech and Howes, Russell and Huang, Po-Yao and Li, Shang-Wen and Misra, Ishan and Rabbat, Michael and Sharma, Vasu and Synnaeve, Gabriel and Xu, Hu and J{\'e}gou, Herv{\'e} and Mairal, Julien and Labatut, Patrick and Joulin, Armand and Bojanowski, Piotr},
  title     = {{DINOv2}: Learning Robust Visual Features without Supervision},
  journal   = {Transactions on Machine Learning Research},
  year      = {2024}
}

@inproceedings{SAM3D,
  author    = {Chen, Xingyu and Chu, Fu-Jen and Gleize, Pierre and Liang, Kevin J. and Sax, Alexander and Tang, Hao and Wang, Weiyao and Guo, Michelle and Hardin, Thibaut and Li, Xiang and Lin, Aohan and Liu, Jiawei and Ma, Ziqi and Sagar, Anushka and Song, Bowen and Wang, Xiaodong and Yang, Jianing and Zhang, Bowen and Doll{\'a}r, Piotr and Gkioxari, Georgia and Feiszli, Matt and Malik, Jitendra},
  title     = {{SAM 3D}: {3Dfy} Anything in Images},
  booktitle = {CVPR},
  year      = {2026}
}

@article{Artisan,
  author  = {Cai, Xudong and Zhu, Ruijie and Shang, Haoliang and Li, Ruining and Pollefeys, Marc and Wu, Shangzhe and Vedaldi, Andrea and Zheng, Chuanxia},
  title   = {Towards Physically Grounded Articulated {3D} Assets: A Multi-Agent Pipeline and Benchmark},
  journal = {arXiv preprint arXiv:2610.13947},
  year    = {2026}
}

@inproceedings{ZebraPose,
  author    = {Su, Yongzhi and Saleh, Mahdi and Fetzer, Torben and Rambach, Jason and Navab, Nassir and Busam, Benjamin and Stricker, Didier and Tombari, Federico},
  title     = {{ZebraPose}: Coarse to Fine Surface Encoding for {6DoF} Object Pose Estimation},
  booktitle = {CVPR},
  year      = {2022}
}

@inproceedings{BOP,
  author    = {Hoda{\v{n}}, Tom{\'a}{\v{s}} and Michel, Frank and Brachmann, Eric and Kehl, Wadim and Buch, Anders Glent and Kraft, Dirk and Drost, Bertram and Vidal, Joel and Ihrke, Stephan and Zabulis, Xenophon and Sahin, Caner and Manhardt, Fabian and Tombari, Federico and Kim, Tae-Kyun and Matas, Ji{\v{r}}{\'i} and Rother, Carsten},
  title     = {{BOP}: Benchmark for {6D} Object Pose Estimation},
  booktitle = {ECCV},
  year      = {2018}
}

@inproceedings{DexYCB,
  author    = {Chao, Yu-Wei and Yang, Wei and Xiang, Yu and Molchanov, Pavlo and Handa, Ankur and Tremblay, Jonathan and Narang, Yashraj S. and Van Wyk, Karl and Iqbal, Umar and Birchfield, Stan and Kautz, Jan and Fox, Dieter},
  title     = {{DexYCB}: A Benchmark for Capturing Hand Grasping of Objects},
  booktitle = {CVPR},
  year      = {2021}
}

@inproceedings{ARCTIC,
  author    = {Fan, Zicong and Taheri, Omid and Tzionas, Dimitrios and Kocabas, Muhammed and Kaufmann, Manuel and Black, Michael J. and Hilliges, Otmar},
  title     = {{ARCTIC}: A Dataset for Dexterous Bimanual Hand-Object Manipulation},
  booktitle = {CVPR},
  year      = {2023}
}

@inproceedings{HOLD,
  author    = {Huang, Di and Ji, Xiaopeng and He, Xingyi and Sun, Jiaming and He, Tong and Shuai, Qing and Ouyang, Wanli and Zhou, Xiaowei},
  title     = {Reconstructing Hand-Held Objects from Monocular Video},
  booktitle = {SIGGRAPH Asia},
  year      = {2022}
}

@inproceedings{PrakashHOI,
  author    = {Prakash, Aditya and Chang, Matthew and Jin, Matthew and Tu, Ruisen and Gupta, Saurabh},
  title     = {{3D} Reconstruction of Objects in Hands without Real World {3D} Supervision},
  booktitle = {ECCV},
  year      = {2024}
}

@inproceedings{HOI4D,
  author    = {Liu, Yunze and Liu, Yun and Jiang, Che and Lyu, Kangbo and Wan, Weikang and Shen, Hao and Liang, Boqiang and Fu, Zhoujie and Wang, He and Yi, Li},
  title     = {{HOI4D}: A {4D} Egocentric Dataset for Category-Level Human-Object Interaction},
  booktitle = {CVPR},
  year      = {2022}
}

@inproceedings{HOT3D,
  author    = {Banerjee, Prithviraj and Shkodrani, Sindi and Moulon, Pierre and Hampali, Shreyas and Han, Shangchen and Zhang, Fan and Zhang, Linguang and Fountain, Jade and Miller, Edward and Basol, Selen and Newcombe, Richard and Wang, Robert and Engel, Jakob Julian and Hodan, Tomas},
  title     = {{HOT3D}: Hand and Object Tracking in {3D} from Egocentric Multi-View Videos},
  booktitle = {CVPR},
  year      = {2025}
}

@inproceedings{TACO,
  author    = {Liu, Yun and Yang, Haolin and Si, Xu and Liu, Ling and Li, Zipeng and Zhang, Yuxiang and Liu, Yebin and Yi, Li},
  title     = {{TACO}: Benchmarking Generalizable Bimanual {Tool-ACtion-Object} Understanding},
  booktitle = {CVPR},
  year      = {2024}
}

@article{MoT,
  author  = {Liang, Weixin and Yu, Lili and Luo, Liang and Iyer, Srini and Dong, Ning and Zhou, Chunting and Ghosh, Gargi and Lewis, Mike and Yih, Wen-tau and Zettlemoyer, Luke and Lin, Xi Victoria},
  title   = {Mixture-of-Transformers: A Sparse and Scalable Architecture for Multi-Modal Foundation Models},
  journal = {Transactions on Machine Learning Research},
  year    = {2025}
}

@inproceedings{MegaPose,
  author    = {Labb{\'e}, Yann and Manuelli, Lucas and Mousavian, Arsalan and Tyree, Stephen and Birchfield, Stan and Tremblay, Jonathan and Carpentier, Justin and Aubry, Mathieu and Fox, Dieter and Sivic, Josef},
  title     = {{MegaPose}: {6D} Pose Estimation of Novel Objects via Render \& Compare},
  booktitle = {CoRL},
  year      = {2022}
}

@inproceedings{EProPnP,
  author    = {Chen, Hansheng and Wang, Pichao and Wang, Fan and Tian, Wei and Xiong, Lu and Li, Hao},
  title     = {{EPro-PnP}: Generalized End-to-End Probabilistic Perspective-n-Points for Monocular Object Pose Estimation},
  booktitle = {CVPR},
  year      = {2022}
}

@inproceedings{ViT,
  author    = {Dosovitskiy, Alexey and Beyer, Lucas and Kolesnikov, Alexander and Weissenborn, Dirk and Zhai, Xiaohua and Unterthiner, Thomas and Dehghani, Mostafa and Minderer, Matthias and Heigold, Georg and Gelly, Sylvain and Uszkoreit, Jakob and Houlsby, Neil},
  title     = {An Image Is Worth 16x16 Words: Transformers for Image Recognition at Scale},
  booktitle = {ICLR},
  year      = {2021}
}

@inproceedings{Hasson20,
  author    = {Hasson, Yana and Tekin, Bugra and Bogo, Federica and Laptev, Ivan and Pollefeys, Marc and Schmid, Cordelia},
  title     = {Leveraging Photometric Consistency over Time for Sparsely Supervised Hand-Object Reconstruction},
  booktitle = {CVPR},
  year      = {2020}
}

@inproceedings{Cao21,
  author    = {Cao, Zhe and Radosavovic, Ilija and Kanazawa, Angjoo and Malik, Jitendra},
  title     = {Reconstructing Hand-Object Interactions in the Wild},
  booktitle = {ICCV},
  year      = {2021}
}

@inproceedings{ContactOpt,
  author    = {Grady, Patrick and Tang, Chengcheng and Twigg, Christopher D. and Vo, Minh and Brahmbhatt, Samarth and Kemp, Charles C.},
  title     = {{ContactOpt}: Optimizing Contact to Improve Grasps},
  booktitle = {CVPR},
  year      = {2021}
}

@inproceedings{Liu21,
  author    = {Liu, Shaowei and Jiang, Hanwen and Xu, Jiarui and Liu, Sifei and Wang, Xiaolong},
  title     = {Semi-Supervised {3D} Hand-Object Poses Estimation with Interactions in Time},
  booktitle = {CVPR},
  year      = {2021}
}

@inproceedings{Tse22,
  author    = {Tse, Tze Ho Elden and Kim, Kwang In and Leonardis, Ale{\v{s}} and Chang, Hyung Jin},
  title     = {Collaborative Learning for Hand and Object Reconstruction with Attention-Guided Graph Convolution},
  booktitle = {CVPR},
  year      = {2022}
}

@inproceedings{KeypointTransformer,
  author    = {Hampali, Shreyas and Sarkar, Sayan Deb and Rad, Mahdi and Lepetit, Vincent},
  title     = {Keypoint Transformer: Solving Joint Identification in Challenging Hands and Object Interactions for Accurate {3D} Pose Estimation},
  booktitle = {CVPR},
  year      = {2022}
}

@inproceedings{DiffHOI,
  author    = {Ye, Yufei and Hebbar, Poorvi and Gupta, Abhinav and Tulsiani, Shubham},
  title     = {Diffusion-Guided Reconstruction of Everyday Hand-Object Interaction Clips},
  booktitle = {ICCV},
  year      = {2023}
}

@inproceedings{HOLDFan,
  author    = {Fan, Zicong and Parelli, Maria and Kadoglou, Maria Eleni and Chen, Xu and Kocabas, Muhammed and Black, Michael J. and Hilliges, Otmar},
  title     = {{HOLD}: Category-Agnostic {3D} Reconstruction of Interacting Hands and Objects from Video},
  booktitle = {CVPR},
  year      = {2024}
}

@inproceedings{gSDF,
  author    = {Chen, Zerui and Chen, Shizhe and Schmid, Cordelia and Laptev, Ivan},
  title     = {{gSDF}: Geometry-Driven Signed Distance Functions for {3D} Hand-Object Reconstruction},
  booktitle = {CVPR},
  year      = {2023}
}

@inproceedings{HO3D,
  author    = {Hampali, Shreyas and Rad, Mahdi and Oberweger, Markus and Lepetit, Vincent},
  title     = {{HOnnotate}: A Method for {3D} Annotation of Hand and Object Poses},
  booktitle = {CVPR},
  year      = {2020}
}

@inproceedings{GDRNet,
  author    = {Wang, Gu and Manhardt, Fabian and Tombari, Federico and Ji, Xiangyang},
  title     = {{GDR-Net}: Geometry-Guided Direct Regression Network for Monocular {6D} Object Pose Estimation},
  booktitle = {CVPR},
  year      = {2021}
}

@inproceedings{SurfEmb,
  author    = {Haugaard, Rasmus Laurvig and Buch, Anders Glent},
  title     = {{SurfEmb}: Dense and Continuous Correspondence Distributions for Object Pose Estimation with Learnt Surface Embeddings},
  booktitle = {CVPR},
  year      = {2022}
}

@inproceedings{TRELLIS,
  author    = {Xiang, Jianfeng and Lv, Zelong and Xu, Sicheng and Deng, Yu and Wang, Ruicheng and Zhang, Bowen and Chen, Dong and Tong, Xin and Yang, Jiaolong},
  title     = {Structured {3D} Latents for Scalable and Versatile {3D} Generation},
  booktitle = {CVPR},
  year      = {2025}
}

@inproceedings{ArticulateAnything,
  author    = {Le, Long and Xie, Jason and Liang, William and Wang, Hung-Ju and Yang, Yue and Ma, Yecheng Jason and Vedder, Kyle and Krishna, Arjun and Jayaraman, Dinesh and Eaton, Eric},
  title     = {{Articulate-Anything}: Automatic Modeling of Articulated Objects via a Vision-Language Foundation Model},
  booktitle = {ICLR},
  year      = {2025}
}

@inproceedings{Real2Code,
  author    = {Zhao, Mandi and Weng, Yijia and Bauer, Dominik and Song, Shuran},
  title     = {{Real2Code}: Reconstruct Articulated Objects via Code Generation},
  booktitle = {ICLR},
  year      = {2025}
}

@inproceedings{VLMo,
  author    = {Bao, Hangbo and Wang, Wenhui and Dong, Li and Liu, Qiang and Mohammed, Owais Khan and Aggarwal, Kriti and Som, Subhojit and Piao, Songhao and Wei, Furu},
  title     = {{VLMo}: Unified Vision-Language Pre-Training with Mixture-of-Modality-Experts},
  booktitle = {NeurIPS},
  year      = {2022}
}

@inproceedings{Ego4D,
  author    = {Grauman, Kristen and Westbury, Andrew and Byrne, Eugene and Chavis, Zachary and Furnari, Antonino and Girdhar, Rohit and Hamburger, Jackson and Jiang, Hao and Liu, Miao and Liu, Xingyu and Martin, Miguel and Nagarajan, Tushar and Radosavovic, Ilija and Ramakrishnan, Santhosh Kumar and Ryan, Fiona and Sharma, Jayant and Wray, Michael and Xu, Mengmeng and Xu, Eric Zhongcong and Zhao, Chen and Bansal, Siddhant and Batra, Dhruv and Cartillier, Vincent and Crane, Sean and Do, Tien and Doulaty, Morrie and Erapalli, Akshay and Feichtenhofer, Christoph and Fragomeni, Adriano and Fu, Qichen and Gebreselasie, Abrham and Gonz{\'a}lez, Cristina and Hillis, James and Huang, Xuhua and Huang, Yifei and Jia, Wenqi and Khoo, Weslie and Kol{\'a}{\v{r}}, J{\'a}chym and Kottur, Satwik and Kumar, Anurag and Landini, Federico and Li, Chao and Li, Yanghao and Li, Zhenqiang and Mangalam, Karttikeya and Modhugu, Raghava and Munro, Jonathan and Murrell, Tullie and Nishiyasu, Takumi and Price, Will and Ruiz Puentes, Paola and Ramazanova, Merey and Sari, Leda and Somasundaram, Kiran and Southerland, Audrey and Sugano, Yusuke and Tao, Ruijie and Vo, Minh and Wang, Yuchen and Wu, Xindi and Yagi, Takuma and Zhao, Ziwei and Zhu, Yunyi and Arbel{\'a}ez, Pablo and Crandall, David and Damen, Dima and Farinella, Giovanni Maria and Fuegen, Christian and Ghanem, Bernard and Ithapu, Vamsi Krishna and Jawahar, C. V. and Joo, Hanbyul and Kitani, Kris and Li, Haizhou and Newcombe, Richard and Oliva, Aude and Park, Hyun Soo and Rehg, James M. and Sato, Yoichi and Shi, Jianbo and Shou, Mike Zheng and Torralba, Antonio and Torresani, Lorenzo and Yan, Mingfei and Malik, Jitendra},
  title     = {{Ego4D}: Around the World in 3,000 Hours of Egocentric Video},
  booktitle = {CVPR},
  year      = {2022}
}

@inproceedings{EPICKitchens,
  author    = {Damen, Dima and Doughty, Hazel and Farinella, Giovanni Maria and Fidler, Sanja and Furnari, Antonino and Kazakos, Evangelos and Moltisanti, Davide and Munro, Jonathan and Perrett, Toby and Price, Will and Wray, Michael},
  title     = {Scaling Egocentric Vision: The {EPIC-KITCHENS} Dataset},
  booktitle = {ECCV},
  year      = {2018}
}

@inproceedings{DexMV,
  author    = {Qin, Yuzhe and Wu, Yueh-Hua and Liu, Shaowei and Jiang, Hanwen and Yang, Ruihan and Fu, Yang and Wang, Xiaolong},
  title     = {{DexMV}: Imitation Learning for Dexterous Manipulation from Human Videos},
  booktitle = {ECCV},
  year      = {2022}
}

@inproceedings{FoundationPose,
  author    = {Wen, Bowen and Yang, Wei and Kautz, Jan and Birchfield, Stan},
  title     = {{FoundationPose}: Unified {6D} Pose Estimation and Tracking of Novel Objects},
  booktitle = {CVPR},
  year      = {2024}
}

@inproceedings{IHOI,
  author    = {Ye, Yufei and Gupta, Abhinav and Tulsiani, Shubham},
  title     = {What's in Your Hands? {3D} Reconstruction of Generic Objects in Hands},
  booktitle = {CVPR},
  year      = {2022}
}

@inproceedings{MoGe2,
  author    = {Wang, Ruicheng and Xu, Sicheng and Dong, Yue and Deng, Yu and Xiang, Jianfeng and Lv, Zelong and Sun, Guangzhong and Tong, Xin and Yang, Jiaolong},
  title     = {{MoGe-2}: Accurate Monocular Geometry with Metric Scale and Sharp Details},
  booktitle = {NeurIPS},
  year      = {2025}
}

@inproceedings{PoseCNN,
  author    = {Xiang, Yu and Schmidt, Tanner and Narayanan, Venkatraman and Fox, Dieter},
  title     = {{PoseCNN}: A Convolutional Neural Network for {6D} Object Pose Estimation in Cluttered Scenes},
  booktitle = {RSS},
  year      = {2018}
}

@book{HartleyZisserman,
  author    = {Hartley, Richard and Zisserman, Andrew},
  title     = {Multiple View Geometry in Computer Vision},
  edition   = {2nd},
  publisher = {Cambridge University Press},
  year      = {2004}
}

@inproceedings{BPnP,
  author    = {Chen, Bo and Parra, Alvaro and Cao, Jiewei and Li, Nan and Chin, Tat-Jun},
  title     = {End-to-End Learnable Geometric Vision by Backpropagating {PnP} Optimization},
  booktitle = {CVPR},
  year      = {2020}
}

@inproceedings{AdamW,
  author    = {Loshchilov, Ilya and Hutter, Frank},
  title     = {Decoupled Weight Decay Regularization},
  booktitle = {ICLR},
  year      = {2019}
}

@inproceedings{ye2026whole,
  author    = {Ye, Yufei and Li, Jiaman and Rong, Ryan and Liu, C. Karen},
  title     = {{WHOLE}: World-Grounded Hand-Object Lifted from Egocentric Videos},
  booktitle = {CVPR Findings},
  year      = {2026}
}

@inproceedings{Wu2026HandHeld,
  author    = {Wu, Jane and Pavlakos, Georgios and Gkioxari, Georgia and Malik, Jitendra},
  title     = {Reconstructing Hand-Held Objects in {3D} from Images and Videos},
  booktitle = {3DV},
  year      = {2026}
}

@inproceedings{Wang_2025_ICCV,
  author    = {Wang, Shibo and He, Haonan and Parelli, Maria and Gebhardt, Christoph and Fan, Zicong and Song, Jie},
  title     = {{MagicHOI}: Leveraging {3D} Priors for Accurate Hand-Object Reconstruction from Short Monocular Video Clips},
  booktitle = {ICCV},
  year      = {2025}
}

@inproceedings{ancsh,
  author    = {Li, Xiaolong and Wang, He and Yi, Li and Guibas, Leonidas J. and Abbott, A. Lynn and Song, Shuran},
  title     = {Category-Level Articulated Object Pose Estimation},
  booktitle = {CVPR},
  year      = {2020}
}

@inproceedings{captra,
  author    = {Weng, Yijia and Wang, He and Zhou, Qiang and Qin, Yuzhe and Duan, Yueqi and Fan, Qingnan and Chen, Baoquan and Su, Hao and Guibas, Leonidas J.},
  title     = {{CAPTRA}: {CAtegory}-Level Pose Tracking for Rigid and Articulated Objects from Point Clouds},
  booktitle = {ICCV},
  year      = {2021}
}

@inproceedings{he2022onepose++,
  author    = {He, Xingyi and Sun, Jiaming and Wang, Yuang and Huang, Di and Bao, Hujun and Zhou, Xiaowei},
  title     = {{OnePose++}: Keypoint-Free One-Shot Object Pose Estimation without {CAD} Models},
  booktitle = {NeurIPS},
  year      = {2022}
}

@inproceedings{hoisdf,
  author    = {Qi, Haozhe and Zhao, Chen and Salzmann, Mathieu and Mathis, Alexander},
  title     = {{HOISDF}: Constraining {3D} Hand-Object Pose Estimation with Global Signed Distance Fields},
  booktitle = {CVPR},
  year      = {2024}
}

@inproceedings{HORT,
  author    = {Chen, Zerui and Potamias, Rolandos Alexandros and Chen, Shizhe and Schmid, Cordelia},
  title     = {{HORT}: Monocular Hand-held Objects Reconstruction with Transformers},
  booktitle = {ICCV},
  year      = {2025}
}

\clearpage
\clearpage
\raggedbottom
\beginappendix

This supplementary material provides architectural and implementation
details, template-construction protocols, and expanded experimental analyses.
Section~\ref{sec:sup-arch} describes the model architecture and geometric
solvers. Section~\ref{sec:sup-templates} details template construction,
coordinate-frame handling, and quality control.
Section~\ref{sec:sup-training} presents the training objectives and
evaluation protocol. Section~\ref{sec:sup-results} reports additional
quantitative results: ARCTIC coverage, per-dataset and per-object results,
pose estimators, ADD on asymmetric objects, retrained ablations, template
frames, and runtime. Section~\ref{sec:sup-mechanism} tests where the metric
scale comes from, Section~\ref{sec:sup-gtfree} evaluates every method
without ground-truth inputs, and Section~\ref{sec:sup-limitations} lists
limitations. Section~\ref{sec:sup-temporal} presents temporal
visualizations of hand--object reconstruction.

\section{Implementation and Architecture Details}
\label{sec:sup-arch}

\subsection{Tokenization and Model Dimensions}
\label{sec:sup-tokens}

\Cref{tab:sup-architecture} summarizes the tensor dimensions and
parameterization of the final model. Each visual observation is a
$448\times448$ crop. A frozen DINOv2 ViT-L/14 encoder with registers
produces $32\times32=1024$ scene tokens. Each object template is
represented by six orthographic views, each resized to $224\times224$
pixels. Each view yields at most $16\times16=256$ patch tokens,
before filtering invalid surface locations. All modalities are projected
to a common width of $256$.

\begin{table}[H]
  \centering
  \footnotesize
  \setlength{\tabcolsep}{15pt}
  \begin{tabular*}{0.85\columnwidth}{@{\extracolsep{\fill}}@{}ll@{}}
    \toprule
    Component & Setting \\
    \midrule
    Scene tokens & $1024$ ($32\times32$ patches) \\
    Template tokens & $\leq 256$ per view ($6$ views) \\
    Hand-joint tokens & $42$ ($2$ hands $\times$ $21$ joints) \\
    WiLoR evidence tokens & $210$ per hand \\
    Token width & $256$ \\
    MoT depth & $4$ layers \\
    Attention heads & $8$ per layer \\
    FFN hidden width & $1024$ ($4\times$ token width) \\
    Hand-refinement passes & $2$ \\
    Trainable joint-model parameters & $13{,}185{,}808$ \\
    \bottomrule
  \end{tabular*}
  \caption{\textbf{Model architecture and dimensions.}
  The DINOv2 and WiLoR backbones are frozen. The parameter count
  includes the trainable components of the joint reconstruction model.}
  \label{tab:sup-architecture}
\end{table}

The object branch first applies a template self-attention block to the
template tokens. Scene and hand tokens then enter the hand--object
Mixture-of-Transformers (MoT). The object branch retains its own template
cross-attention and feed-forward network (FFN), while the hand branch
uses separate normalization, QKV, output, and FFN projections. We follow
the established MoT design of modality-specific parameters with
global self-attention~\citep{MoT}. The key
mechanism couples hand-conditioned depth with template-space PnP
described in Sec.~3.3 of the main paper. The scene tokens serve as the initial object tokens in the hand-object MoT, whereas the template tokens are maintained as a separate geometric reference and are accessed through object-to-template cross-attention.

\subsection{Hand-Token Geometry}
\label{sec:sup-hand-tokens}

The hand tokens are initialized from the 3D joints of the
MANO estimates provided by the frozen WiLoR model. Each hand-joint token is constructed by combining three feature groups:
a learned joint/side embedding, a sinusoidal image-position encoding
evaluated at the projected joint location, and a six-dimensional
geometric embedding. The geometric features comprise:
\begin{enumerate}
  \item three wrist-relative joint offsets, normalized by the mean
  wrist-to-joint distance of the corresponding hand;
  \item the log depth ratio between the joint and its wrist;
  \item the log angular hand size, defined as hand size divided by
  wrist depth; and
  \item the log crop zoom, defined as focal length divided by crop
  side length.
\end{enumerate}
All geometric features are scale-free and therefore do not directly
encode absolute metric depth. Metric information is introduced
separately through the hand-conditioned depth branch. Invalid hands
are represented by dummy tokens and masked from the valid key set. 

\subsection{MoT Layer Order and Attention Masks}
\label{sec:sup-mot-order}
The operations within each hand--object MoT layer are summarized in
\Cref{alg:mot}. Modality-specific projections feed a single
attention softmax over concatenated hand and object tokens.
The pseudocode highlights information flow; routine residual
connections and intermediate normalization details are omitted.
\begin{algorithm}[t]
\caption{Bidirectional Hand--Object MoT Layer}
\label{alg:mot}
\begin{algorithmic}[1]
\Require Hand/object tokens $X_h,X_o$; template tokens $Z_t$;
         WiLoR tokens $E_h$; attention mask $M$
\Ensure Updated hand tokens $X_h^+$ and object tokens $X_o^+$
\State \textbf{Modality-specific projection:}
\State $\bar X_h \gets \operatorname{LN}_h(X_h)$
\State $\bar X_o \gets \operatorname{LN}_o(X_o)$
\For{$m \in \{h,o\}$}
    \State $Q_m \gets \bar X_m W_{Q,m}$
    \State $K_m \gets \bar X_m W_{K,m}$
    \State $V_m \gets \bar X_m W_{V,m}$
\EndFor
\State \textbf{Joint attention with masked keys:}
\State $Q \gets [Q_h;Q_o],\quad
       K \gets [K_h;K_o],\quad
       V \gets [V_h;V_o]$
\State $A \gets \operatorname{Softmax}
       \left(QK^\top/\sqrt{d_k}+M\right)$
\State $Y \gets AV$
\State $(Y_h,Y_o) \gets
       \operatorname{Split}(Y)$
\State \textbf{Modality-specific output projection:}
\State $Y_h \gets Y_h W_{O,h}$
\State $Y_o \gets Y_o W_{O,o}$
\State \textbf{Object-to-template cross-attention:}
\State $Y_o \gets
       \operatorname{CrossAttn}_o(Y_o,Z_t,Z_t)$
\State \textbf{Independent modality-specific FFNs:}
\State $X_h^+ \gets \operatorname{FFN}_h(Y_h)$
\State $X_o^+ \gets \operatorname{FFN}_o(Y_o)$
\If{joint hand-refinement path is active}
    \State \textbf{Hand-to-WiLoR evidence cross-attention:}
    \State $X_h^+ \gets
       \operatorname{CrossAttn}_h(X_h^+,E_h,E_h)$
\EndIf
\State \Return $X_h^+,X_o^+$
\end{algorithmic}
\end{algorithm}
The mask $M$ excludes invalid keys and selectively disables
object queries attending to hand keys during object--hand dropout.
The joint attention uses one softmax over all valid hand and object
keys; it does not use separate within-modality and
cross-modality softmax operations. Invalid hand keys are always masked. During object--hand dropout,
hand keys are masked only for object queries. Hand queries retain access to object keys, while
within-modality attention remains unchanged. This intervention
blocks hand-to-object information flow while preserving object-to-hand
information flow. When no valid hand is present, the object computation
reduces to the original hand-free object branch.
Only the hand-side value projection is zero-initialized. The
corresponding query/key projections, attention output projection, and
attention residual are not zero-initialized. The WiLoR-evidence
cross-attention output projection and the final hand-refinement head
are initialized to zero independently.

\subsection{Hand Refinement and Metric Depth}
\label{sec:sup-hand-depth}

\paragraph{Hand initialization and camera-space geometry.}
A frozen WiLoR model initializes the MANO pose, shape,
and global translation for each hand. Its weak-perspective
prediction is converted into a camera-space metric
translation using the crop geometry and camera intrinsics.
The MANO forward kinematics then produces 3D joints and
vertices in the camera coordinate system. In particular,
the metric depth of joint $j$ is given by
\begin{equation}
z_j = \mathbf e_3^\top\mathbf J_j^{\mathrm{cam}},
\end{equation}
where $\mathbf J_j^{\mathrm{cam}}$ denotes its camera-space
position. Thus, $z_j$ is not the depth of the joint in the
MANO local coordinate system, but its depth after applying
the estimated global hand pose and translation.

\paragraph{Hand refinement and depth-anchor selection.}
After each MoT layer, the 21 joint tokens of each hand
cross-attend to the corresponding 210 WiLoR image tokens.
Two successive refinement passes predict updates to the
global rotation, depth scaling, and lateral translation.
The updated MANO parameters are passed through forward
kinematics to obtain the refined joints and vertices.
Earlier refinement passes receive deep supervision.

For clarity, let $\mathbf J^{(0)}$ denote the initial
WiLoR prediction, and let $\mathbf J^{(1)}$ and
$\mathbf J^{(2)}$ denote the outputs of the first and
second refinement passes, respectively. The final
model uses the joints entering the final refinement
pass as the metric depth reference:
\begin{equation}
\mathbf J_{\mathrm{anchor}}
=
\operatorname{sg}\left(\mathbf J^{(1)}\right),
\end{equation}
where $\operatorname{sg}(\cdot)$ denotes stop-gradient.
Therefore, the deployed depth branch uses the
once-refined WiLoR estimate, rather than the initial
WiLoR prediction or the final refinement output.

During Stage~1, ground-truth camera-space hand joints
are used instead. The transition between these two
sources is described in \cref{sec:sup-curriculum}.

\paragraph{Patch-to-joint depth association.}
The hand-conditioned depth module takes object scene
tokens $\mathbf x_p$ and hand-joint tokens $\mathbf h_j$
as inputs. It computes patch-to-joint affinities using
learned query and key projections:
\begin{equation}
\mathbf q_p=W_q\mathbf x_p,\qquad
\mathbf k_j=W_k\mathbf h_j,
\end{equation}
\begin{equation}
\alpha_{pj}=
\operatorname{Softmax}_{j\in\mathcal J_{\mathrm{valid}}}
\left(
\frac{\mathbf q_p^\top\mathbf k_j}{\sqrt{D}}
\right).
\end{equation}
The valid joints from both hands are concatenated into
a single set of up to 42 joints. Invalid joints are
excluded from the attention key set.

Unlike the feature aggregation in the MoT, this depth
attention uses the logarithms of metric joint depths
as its values. The object-specific depth correction
is predicted independently from each object scene token:
\begin{equation}
\delta_p = f_{\mathrm{depth}}(\mathbf x_p).
\end{equation}
The resulting depth prediction is
\begin{equation}
\log\hat d_p =
\sum_{j\in\mathcal J_{\mathrm{valid}}}
\alpha_{pj}\log z_j+\delta_p.
\end{equation}

The residual prediction is zero-initialized, allowing
the depth branch to start from the hand-derived metric
reference and learn patch-dependent corrections during
training. It is distinct from the 3D correspondence
residual, which is predicted by a separate head to
refine template-space coordinates. No direct target
for the attention distribution or the depth residual
is provided. Instead, both are learned through the
metric depth and hand-conditioned scale objectives.

\paragraph{Metric depth supervision.}
The ground-truth depth target is obtained independently
from the hand joints. We transform the object surface
using its ground-truth articulation, pose, and metric
scale, project the resulting points into the image, and
apply z-buffer visibility testing. Each valid image patch
is assigned the depth of its corresponding visible
object surface point. Patches without valid foreground,
hand information, or positive surface depth are excluded.

Let $d_p^*$ denote the resulting ground-truth object
surface depth. The prediction is supervised in
log-depth space using an uncertainty-aware penalty:
\begin{equation}
e_p^d =
\log(\hat d_p+\epsilon)
-
\log(d_p^*+\epsilon).
\end{equation}
We use the following uncertainty-aware regression term:
\begin{equation}
\mathcal N(e,u)
=
|e|+
\operatorname{sg}(|e|)\exp(-u)+u,
\end{equation}
where $u$ is the predicted log uncertainty. The metric
depth objective is
\begin{equation}
\mathcal L_{\mathrm{depth}}
=
\frac{1}{|\mathcal P_{\mathrm{depth}}|}
\sum_{p\in\mathcal P_{\mathrm{depth}}}
\mathcal N(e_p^d,u_p^d).
\end{equation}
Consequently, the attention weights and depth residual
receive supervision through the final object-surface
depth prediction, rather than through manually assigned
hand-joint correspondences.

\paragraph{Hand-conditioned scale supervision.}
The PnP reconstruction provides an unscaled template
depth $\hat Y_{p,z}$ for each selected object patch.
The corresponding scale observation is
\begin{equation}
\log\hat s_p =
\log\hat d_p-\log\hat Y_{p,z}.
\end{equation}
We aggregate these observations using foreground,
correspondence-neighborhood, and depth-uncertainty
weights:
\begin{equation}
w_{0,p} =
\sigma(fg_p)m_p
\mathbb I[\hat Y_{p,z}>10^{-3}],
\qquad
w_p=w_{0,p}b_p^{-2}.
\end{equation}
Here $\sigma$ is the logistic function, $fg_p$ the foreground logit of
patch $p$, $m_p$ the template-neighbourhood probability mass of its
correspondence read-out (\cref{sec:sup-pnp}), and $b_p=\exp(u^d_p)$ its
predicted depth uncertainty. The frame-level hand-conditioned scale is
\begin{equation}
\log\hat s_h =
\frac{\sum_p w_p\log\hat s_p}
{\sum_p w_p}.
\end{equation}
Its supervision is defined against the ground-truth
metric scale:
\begin{equation}
\mathcal L_{\mathrm{scale}}^{\mathrm{hand}}
=
\mathbb I_{\mathrm{hand}}
\mathcal N\left(
\log\hat s_h-\log s^*,
u_h
\right),
\end{equation}
where $\mathbb I_{\mathrm{hand}}$ indicates that valid
hand information and positive correspondence support
are available.

The PnP pose and correspondence-derived template
coordinates are detached in this scale objective.
Thus, the hand-conditioned scale loss does not update
the PnP pose through this path. The uncertainty
predictions are also computed from detached features
to calibrate confidence without changing the shared
feature representations through uncertainty estimation.

At inference, the hand-conditioned scale is selected
when a valid hand is present and
$\sum_p w_{0,p}>10^{-6}$. Otherwise, the model falls
back to its independently predicted appearance-based
scale. The appearance branch is therefore retained
as a fallback rather than fused unconditionally with
the hand-conditioned estimate.

\subsection{Correspondence-Based PnP and Hinge-PnP}
\label{sec:sup-pnp}

\paragraph{Network inputs.}
The correspondence head predicts a soft distribution over valid template
tokens, a residual 3D offset, a foreground logit, a part label, and a
PnP confidence weight. The readout selects the highest-scoring template
token and computes a soft average within its local template
neighborhood before adding the residual. The $256$ image patches with
the largest product of foreground probability and neighborhood mass
are retained. Each selected patch provides (i) a rest-pose template
point $\mathbf{x}$, (ii) a base/moving-part indicator, and
(iii) a confidence weight $w$. Rest-pose coordinates are used because
the six-view coordinate maps are rendered before articulation. The
template hinge axis $\mathbf{a}$ and pivot $\mathbf{p}$ are known
inputs to the solver.

\paragraph{Articulated projection model.}
Let $m\in\{0,1\}$ indicate whether a correspondence belongs to the
base or moving part, respectively. For a normalized hinge axis
$\mathbf{a}$ and pivot $\mathbf{p}$, define
\begin{equation}
  A(\mathbf{x};q,m)=
  \begin{cases}
    \mathbf{x}, & m=0,\\[2pt]
    \mathbf{p}+
    \mathbf{R}_{\mathbf{a}}(q)(\mathbf{x}-\mathbf{p}), & m=1,
  \end{cases}
  \label{eq:sup-articulation}
\end{equation}
where $\mathbf{R}_{\mathbf{a}}(q)$ denotes rotation by angle $q$ about
the hinge axis. The corresponding camera-space point is
\begin{equation}
\mathbf{x}_c^{\mathrm{tmpl}}=\mathbf R A(\mathbf{x};q,m)+\boldsymbol{\tau},
\end{equation}
Here $\mathbf{x}_c^{\mathrm{tmpl}}$ is the unscaled camera-frame point in
template units, whereas $\mathbf{x}_c$ is reserved for
metric camera coordinates. The final metric translation
is $\mathbf{T}=s\boldsymbol{\tau}$.

The solver minimizes a confidence-weighted robust reprojection
objective of the form
\begin{equation}
  \min_{\mathbf{R},\boldsymbol{\tau},q}
  \sum_i w_i\,
  \rho_{\mathrm{Huber}}\!\left(
    \left\|
      \mathbf{u}_i-
      \pi_K\!\left(
        \mathbf{R}A(\mathbf{x}_i;q,m_i)+\boldsymbol{\tau}
      \right)
    \right\|_2
  \right),
  \label{eq:sup-hinge-objective}
\end{equation}
where $\mathbf{u}_i$ is the observed image location,
$\pi_K(\cdot)$ denotes projection using camera intrinsics $K$,
and $w_i$ is the predicted correspondence confidence.

\paragraph{Global initialization and joint optimization.}
The solver proceeds as follows:
\begin{enumerate}
  \item \textbf{Base-only rotation search.}
  For each of $2048$ candidate rotations (a fixed, near-uniform set
  obtained from random unit quaternions with a fixed seed), translation is computed
  in closed form by weighted least squares using only base points.
  Candidates are ranked by robust reprojection error, and the best
  $16$ are retained.

  \item \textbf{Joint-angle search.}
  For each retained candidate, nine values of $q$ are sampled within
  the joint limits and scored using both base and moving-part points.

  \item \textbf{Seven-parameter LM refinement.}
  Each candidate initializes $15$ Levenberg--Marquardt iterations
  with a Huber threshold of $4$ pixels and initial damping of
  $10^{-2}$. The joint-angle Jacobian is nonzero only for moving-part
  points and is proportional to
  $\mathbf{R}\bigl(\mathbf{a}\times
  (A(\mathbf{x};q,1)-\mathbf{p})\bigr)$.
  If no moving part is visible, $q$ is frozen. No box-consistency
  test is applied to the candidates in any reported result.

  \item \textbf{Differentiable refinement.}
  At the selected optimum, one differentiable Gauss--Newton update
  is applied. The Jacobian is detached, while gradients through the
  residuals and confidence weights are retained. This provides a
  local surrogate gradient to the correspondence head without
  differentiating through the discrete global search.
\end{enumerate}

\paragraph{Articulation observability.}
The joint angle can be recovered only when the hinge axis and pivot
are known, part assignments are sufficiently accurate, and enough
moving-part surface is visible. Base points constrain the global pose,
while moving-part observations provide the additional evidence needed
to estimate rotation about the hinge.

\paragraph{Coordinate-frame implications.}
Hinge-PnP does not require a global dataset canonical frame: the hinge
axis and pivot are supplied separately for each template. A
generated articulated template can therefore remain in its native coordinate
system, provided that its ground-truth hinge axis and pivot are
expressed in the same frame. Our current articulated assets use
reference-based registration for label consistency and quality
control; this is a property of the current asset-construction
protocol, not a mathematical requirement of the PnP solver.

\section{Template Preparation and Quality Control}
\label{sec:sup-templates}

\subsection{Rigid Template Generation}
\label{sec:sup-rigid-generation}

Each rigid template is generated by SAM\,3D from a single RGB frame of
the object and an object mask rendered from the ground-truth pose of
that frame. For each object we generated three templates from three
different frames and use the same one of them in every experiment. For
TACO, the source frames are third-person views from recordings of the
training pool; for HOT3D, they come from other recordings of the same
object. For the unseen-test objects, $9$ of the $10$ source frames come
from recordings that are not evaluated; for one TACO object the source
frame is a third-person view of an evaluated recording.

For TACO, HOT3D, and DexYCB, generated meshes retain their
generator-native coordinate frames during inference; no
deployment-time registration or metric rescaling is applied. An
offline oracle similarity transform is used only to convert training
pose labels into the corresponding generator-native frames. HOI4D
rigid templates follow a separate oracle-aligned protocol, as
described below.

Generated rigid assets with a symmetric Chamfer distance exceeding
$5\%$ of the object diameter are not used as generated templates
during training. The corresponding training examples instead use
ground-truth templates. The evaluation uses every generated asset
without this filter. The retained training assets have a median
Chamfer distance of $1.7\%$ of the object diameter (the value
quoted in the main paper). For the $10$ generated test templates the
median is $1.8\%$ and the maximum $5.7\%$; one of them exceeds $5\%$.

Generated templates exist for $10$ of the $31$ TACO and HOT3D
unseen-test objects (all $3$ HOT3D objects and $7$ of the $28$ TACO
objects). The generated-template test set contains every test frame of
these $10$ objects ($1{,}897$ frames), so the paired comparison in the
main paper uses no frame-level selection.

\subsection{Articulated Template Generation}
\label{sec:sup-articulated-generation}

For articulated objects, an LLM agent builds a URDF-style model
from simplified part geometries and a revolute joint. The
generated model is aligned to the dataset CAD frame using a
similarity transform, and part labels and hinge conventions
are transferred through nearest-point assignment. If the
generated moving part covers less than half of the reference
moving-part surface, the asset is stored as rigid.

Each articulated asset is then checked against the reference model and
labelled FAIL, WARN or PASS. FAIL means that more than $50\%$ of the
moving part is missing, extraneous geometry exceeds $30\%$, or no
generated joint moves the reference moving part (part IoU below
$0.15$). WARN means a part IoU below $0.3$, a hinge-axis error above
$20^\circ$, a hinge-line offset above $30$\,mm, a fitted scale outside
$[0.67,1.5]$, or more than $30\%$ of the surface missing. FAIL assets
are discarded; PASS and WARN assets are both used. On the $53$ HOI4D
test instances, $3$ assets pass, $29$ are WARN and $21$ FAIL. The two
generated articulated templates in the unseen test set (two laptops)
are WARN assets with hinge-line offsets of $55$ and $61$\,mm, which
explains much of their degradation (\cref{sec:sup-limitations}).

\paragraph{Using video frames to guide template generation.}
We also tested whether interaction frames improve the generated joints:
an LLM first predicts the part and joint structure from eight sampled
frames, and this note and four frames are added to the generator's
prompt. A joint counts as correct if it is revolute, its axis error is
within $20^\circ$, and its hinge-line offset is within $0.10\times$ the
object diagonal after aligning the static part. On $27$ HOI4D instances
($43$ runs per setting), the variant produced $34$ correct joints and
the original generator $32$ (sign test $p=1.0$), at the same cost per
run. On $16$ Lamp and Stapler instances, the variant was correct on $5$
and the original on $6$. Video guidance therefore gives no measurable
benefit, and all reported results use the original generator.

\subsection{Coordinate-Frame-Aware Label Construction}
\label{sec:sup-frame-labels}

To construct supervision under template-frame mismatch, an offline
similarity transform maps the generated frame to the ground-truth
frame:
\begin{equation}
  \mathbf{x}_{\mathrm{GT}}
  =a\mathbf{R}_A\mathbf{x}_{\mathrm{gen}}+\mathbf{b}_A.
  \label{eq:sup-frame-transform}
\end{equation}
For rigid SAM\,3D assets, the transform is composed of a similarity fit
of the generated mesh to the ground-truth mesh in the source frame and
the ground-truth pose of that frame. For articulated
assets, it is obtained by scale-aware ICP. This transform
is used exclusively for offline label construction and quality
control; it is not provided to the reconstruction network at
inference time.

For native-frame rigid templates, pose supervision is converted
into the generated-template coordinate system. Let the normalized
template coordinate be $\tilde{\mathbf{x}}=n_s(\mathbf{x}_{\mathrm{gen}}-\mathbf{n}_t)$
and let a ground-truth point be $s\mathbf{R}_{\mathrm{gt}}\mathbf{x}_{\mathrm{GT}}+\mathbf{T}_{\mathrm{gt}}$
in the camera. Substituting \cref{eq:sup-frame-transform} gives the
labels of the model parameterization $s_t(\mathbf{R}_t\tilde{\mathbf{x}}+\boldsymbol{\tau}_t)$:
\begin{equation}
  \begin{aligned}
  \mathbf{R}_t&=\mathbf{R}_{\mathrm{gt}}\mathbf{R}_A,
  \qquad
  s_t=\frac{s\,a}{n_s},\\
  \boldsymbol{\tau}_t&=\frac{s\,\mathbf{R}_{\mathrm{gt}}\bigl(a\mathbf{R}_A\mathbf{n}_t+\mathbf{b}_A\bigr)+\mathbf{T}_{\mathrm{gt}}}{s_t}.
  \end{aligned}
  \label{eq:sup-frame-labels}
\end{equation}

The generated mesh is then transformed using the converted labels
and projected into the image with z-buffer visibility testing. Each
visible image patch is assigned the rest-pose coordinate of the
generated vertex that projects onto it. Consequently, correspondence
supervision is defined directly in the generated template frame and
does not require pointwise correspondence between the generated and
ground-truth meshes. Local geometric differences remain as bounded
label noise rather than being removed through exact surface matching.

To avoid supervising regions with incompatible geometry, a
foreground-consistency mask is constructed by rendering the
generated and ground-truth foregrounds independently under their
respective labels. Patches with inconsistent foreground are ignored
by the foreground and correspondence losses, restricting supervision
to image regions where the generated geometry is compatible with
the observation.

Rotation is not directly regressed. Instead, supervision is provided
by patch-to-template correspondence losses and vertex error after
differentiable PnP, using the same generated vertices under the
predicted and converted ground-truth poses. Rotation labels, vertex
targets, and symmetry-aware evaluation are therefore defined in the
same template frame; the ground-truth rotation is never copied
unchanged to a differently oriented generated mesh.

Rigid assets whose aligned Chamfer distance exceeds $5\%$ of the
ground-truth object diameter are replaced by ground-truth templates
during training but retained as generated assets for evaluation.

Two template-frame protocols are used in the current library.
TACO, HOT3D, and DexYCB rigid assets retain their generator-native
frames and use $\mathbf{R}_A$ only in label construction. HOI4D
rigid assets and the current ARCTIC/HOI4D articulated assets are
oracle-aligned to the ground-truth frame, for which
$\mathbf{R}_A=\mathbf{I}$. These results therefore use oracle
template orientation and are not evidence of deployment on
arbitrary unaligned generated assets. The hinge-PnP implementation
can also consume an axis and pivot transformed into a native
template frame; oracle alignment is therefore not required by
the solver itself.

\subsection{Six-View Representation and Dual-Source Supervision}
\label{sec:sup-six-view}

Each mesh is rendered orthographically from six axis-aligned views along
$\pm x$, $\pm y$, and $\pm z$ at a resolution of $512\times512$
pixels. Vertex colors are retained, and each rendered patch stores
its corresponding 3D surface coordinate.

For objects with both scanned and generated assets, a deterministic
hash of the image path assigns approximately half of the eligible
frames to each template source. This assignment remains fixed across
all training stages, ensuring consistent source selection. Dual-source
supervision exposes the model to asset variation without introducing
additional physical objects or manipulation sequences.

\section{Training and Evaluation Details}
\label{sec:sup-training}

\subsection{Three-Stage Training Curriculum}
\label{sec:sup-curriculum}

\begin{table}[t]
  \centering
  \footnotesize
  \setlength{\tabcolsep}{15pt}
  \begin{tabular*}{0.85\columnwidth}{@{\extracolsep{\fill}}@{}cllc@{}}
    \toprule
    Stage & Data / hand input & Initialization & Budget \\
    \midrule
    1 & \shortstack[l]{All five datasets;\\GT hands}
      & \shortstack[l]{Frozen visual\\features} & $16.8$M \\
    2 & \shortstack[l]{Exocentric;\\estimated hands}
      & Stage-1 best & $8$M \\
    3 & \shortstack[l]{Egocentric;\\estimated hands}
      & Stage-2 best & $8$M \\
    \bottomrule
  \end{tabular*}
  \caption{\textbf{Three-stage training curriculum.}
  Stage~1 isolates object localization using clean hand information.
  Stage~2 adapts the object and hand branches to estimated hands, and
  Stage~3 adapts the joint model to egocentric manipulation.
  The DINOv2 and WiLoR backbones remain frozen throughout training.}
  \label{tab:sup-curriculum}
\end{table}

\begin{table}[t]
  \centering
  \footnotesize
  \setlength{\tabcolsep}{2pt}
  \begin{tabular*}{0.85\columnwidth}{@{\extracolsep{\fill}}@{}lccc@{}}
    \toprule
    Module & Stage 1 & Stage 2 & Stage 3 \\
    \midrule
    DINOv2 backbone
      & Frozen & Frozen & Frozen \\
    WiLoR backbone
      & Not used & Frozen & Frozen \\
    WiLoR token projection
      & Not used & Trainable & Trainable \\
    Scene and template encoders
      & Trainable & Trainable & Trainable \\
    Object and hand experts (MoT)
      & Trainable & Trainable & Trainable \\
    Correspondence and foreground heads
      & Trainable & Trainable & Trainable \\
    3D correspondence residual head
      & Trainable & Trainable & Trainable \\
    Hand-conditioned depth branch
      & Trainable & Trainable & Trainable \\
    Appearance-scale branch
      & Trainable & Trainable & Trainable \\
    Hand-refinement head
      & Not used & Trainable & Trainable \\
    \bottomrule
  \end{tabular*}
  \caption{\textbf{Module trainability across training stages.}
  Frozen backbones are used for feature extraction without
  updating their parameters. The WiLoR token projection and
  output normalization are trainable in Stages~2--3, while
  the original WiLoR backbone remains frozen.}
  \label{tab:sup-trainability}
\end{table}

The three-stage curriculum progressively transitions
from reliable hand geometry to estimated hand inputs
at inference time.

\paragraph{Stage 1: Learning from ground-truth hand geometry.}
Stage~1 uses all five training datasets and provides
ground-truth 3D hand joints directly to the object
reconstruction network. The camera-space joints serve
two complementary roles: they are encoded into
scale-normalized hand tokens for hand--object
interaction, and their metric depths are used by
the hand-conditioned depth branch. No WiLoR prediction
or hand-refinement module is used at this stage.
This allows the object branch to learn template
correspondence, metric depth estimation, and scale
recovery with accurate hand geometry.

\paragraph{Stage 2: Adaptation to estimated hands.}
Stage~2 initializes from the best Stage~1 checkpoint
and introduces the hand reconstruction branch on
exocentric interaction data. A frozen WiLoR backbone
provides the initial MANO pose, shape, and translation.
Two trainable refinement passes then update the hand
reconstruction. Ground-truth hand annotations remain
available as supervision for hand reconstruction and
interaction losses, but are no longer provided as the
default input to the object branch. The object branch
instead receives the estimated hand geometry, making
the depth and scale prediction paths operate under
the same type of hand input used at inference.

\paragraph{Stage 3: Egocentric adaptation.}
Stage~3 initializes from the best Stage~2 checkpoint
and continues joint training on egocentric manipulation
data. The model retains the same hand initialization
and refinement architecture while adapting its
hand--object interaction features and reconstruction
heads to first-person observations. This final stage
bridges the training distribution and the intended
egocentric reconstruction setting.

Throughout all three stages, the DINOv2 backbone
remains frozen. The WiLoR backbone is frozen whenever
it is used, while its token projection layers are
optimized jointly with the reconstruction network
in Stages~2--3.

Stage~3 is trained on four A800 GPUs with a global batch size of $64$,
using AdamW~\citep{AdamW} and an initial learning rate of $1.4\times10^{-4}$
with cosine decay. The $8$M-sample budget corresponds to
$125{,}000$ optimization steps. Checkpoints are evaluated every
$0.5$M samples (one epoch; epoch~8 = $4$M samples). Hand--object dropout is applied with probability
$0.3$.

During training, the object-crop enlargement factor is sampled from
$[1.1,1.5]$, while evaluation uses a fixed factor of $1.3$.
Camera-roll augmentation is applied within $\pm30^\circ$ with
probability $0.5$, and synthetic occluders are introduced with
probability $0.3$. Egocentric fisheye images are undistorted using
the corresponding pinhole-camera calibration before cropping.

Stage~3 additionally perturbs the template frame (with probability
$0.25$ one of the $24$ axis-aligned frames, with probability $0.5$ a
small random rotation with a half-normal angle of scale $10^\circ$),
uses photometric template variants (each sample sees one of eight
variants or the original template with equal probability), and adds one
mismatched-template negative: the template tokens of another object of
the same dataset are appended as extra columns of the correspondence
softmax with zero target, so the negative has no separate loss term.
\Cref{tab:sup-losses} lists the active loss terms and weights of the
final model.

\begin{table}[t]
  \centering
  \footnotesize
  \setlength{\tabcolsep}{8pt}
  \begin{tabular*}{0.85\columnwidth}{@{\extracolsep{\fill}}@{}lll@{}}
    \toprule
    Stage & Loss term & Weight \\
    \midrule
    1 & Correspondence, 3D residual, foreground & 1.0 each \\
    1 & Metric depth, hand-conditioned scale & 1.0 each \\
    1 & Appearance-scale estimation & 1.0 \\
    1 & 3D vertex reconstruction & 1.0 \\
    1 & Contact & 1.0 \\
    \midrule
    2--3 & Correspondence, 3D residual, foreground & 1.0 each \\
    2--3 & Metric depth, hand-conditioned scale & 1.0 each \\
    2--3 & Appearance-scale estimation & 1.0 \\
    2--3 & 3D vertex reconstruction & 1.0 \\
    2--3 & Final hand refinement & 1.0 \\
    2--3 & Intermediate hand-refinement pass & 0.5 \\
    2--3 & Pixel term within hand losses & 0.01 \\
    2--3 & Initializer-preserving hinge & 1.0 \\
    2--3 & Contact, wrist--object relative position & 1.0 each \\
    \bottomrule
  \end{tabular*}
  \caption{\textbf{Active training objectives and loss weights.}
  The appearance-scale branch uses log-scale L1 supervision
  in Stage~1 and uncertainty-aware NLL supervision in
  Stages~2--3. The pixel term is included within the hand
  refinement objective rather than applied as a separate
  loss. The per-hand contact distance clamp is 0.1\,m and
  is applied inside the contact objective (\cref{sec:sup-loss-definitions}).}
  \label{tab:sup-losses}
\end{table}

\subsection{Training Objectives}
\label{sec:sup-loss-definitions}
We list the objectives as implemented. Let $p$ index image patches,
$h\in\{\mathrm{L},\mathrm{R}\}$ the hands, and let averages run over
the valid elements of each set. $\mathcal N(e,u)=|e|+\operatorname{sg}(|e|)\exp(-u)+u$
is the uncertainty-aware penalty of \cref{sec:sup-hand-depth}.

\paragraph{Object terms (all stages).}
\begin{itemize}
  \item \emph{Correspondence} $\mathcal L_{\mathrm{corr}}$: cross-entropy between
  the soft target over template tokens and the predicted distribution,
  computed over the own template tokens and the tokens of the
  mismatched-template negative (zero target). Patches with inconsistent
  generated and ground-truth foregrounds are excluded.
  \item \emph{Residual} $\mathcal L_{\mathrm{res}}$: smooth-$\ell_1$ ($\beta=0.05$)
  between the read-out template coordinate (selected token, neighbourhood
  average and residual) and its target.
  \item \emph{Foreground} $\mathcal L_{\mathrm{fg}}$: binary cross-entropy on
  patches with consistent foreground labels.
  \item \emph{Vertex} $\mathcal L_{\mathrm{vertex}}$: mean 3D distance between
  the template vertices posed with the predicted $(\mathbf R,\boldsymbol\tau,q)$
  and with the ground-truth pose, both at the ground-truth scale, clamped
  at $0.5$\,m per frame. The gradient reaches the correspondences through
  the differentiable PnP step. In Stage~1 it is enabled after $1{,}500$ steps.
  \item \emph{Metric depth} $\mathcal L_{\mathrm{depth}}$ and
  \emph{hand-conditioned scale} $\mathcal L_{\mathrm{scale}}^{\mathrm{hand}}$:
  as defined in \cref{sec:sup-hand-depth}.
  \item \emph{Appearance scale} $\mathcal L_{\mathrm{scale}}^{\mathrm{app}}$:
  $|\log\hat s_{\mathrm{app}}-\log s^*|$ in Stage~1 and
  $\mathcal N(\log\hat s_{\mathrm{app}}-\log s^*,u_{\mathrm{app}})$ in Stages~2--3.
  \item \emph{Contact} $\mathcal L_{\mathrm{contact}}$: contact pairs are the
  ground-truth hand vertices within $3$\,mm of the ground-truth object
  surface, each paired with its nearest surface sample. In Stage~1 the
  predicted object surface is pulled towards the ground-truth hand; in
  Stages~2--3 the refined hand vertices are pulled towards the detached
  predicted object surface. The per-hand mean pair distance is clamped at
  $0.1$\,m.
\end{itemize}

\paragraph{Hand terms (Stages 2--3).}
For refinement pass $r$, let $E^{(r)}_{\mathrm{abs}}$ be the mean 3D joint
error, $E^{(r)}_{\mathrm{rel}}$ the root-relative mean joint error and
$E^{(r)}_{\mathrm{px}}$ the mean 2D reprojection error of a valid hand. Then
\begin{equation}
\begin{aligned}
  \mathcal L_{\mathrm{hand}}
  &=\sum_{r=1}^{2}\lambda_r
  \bigl(E^{(r)}_{\mathrm{abs}}+E^{(r)}_{\mathrm{rel}}\\
  &\qquad+0.01\,E^{(r)}_{\mathrm{px}}\bigr),
  \qquad \lambda_1=0.5,\ \lambda_2=1,
\end{aligned}
  \label{eq:loss-hand}
\end{equation}
and the initializer-preserving hinge compares the final pass with the
detached WiLoR initialization $\mathbf J^{(0)}$:
\begin{equation}
  \mathcal L_{\mathrm{init}}=\max\bigl(0,E^{(2)}_{\mathrm{abs}}-E^{(0)}_{\mathrm{abs}}\bigr)
  +\max\bigl(0,E^{(2)}_{\mathrm{rel}}-E^{(0)}_{\mathrm{rel}}\bigr),
  \label{eq:loss-initializer}
\end{equation}
without a margin. The relative wrist--object term is
\begin{equation}
  \mathcal L_{\mathrm{rel}}=\operatorname{smooth}\text{-}\ell_1^{\beta=0.01}
  \Bigl[\bigl(\hat{\mathbf c}_o-\operatorname{sg}(\hat{\mathbf w}^{(1)}_h)\bigr)
  -\bigl(\mathbf c^*_o-\mathbf w^*_h\bigr)\Bigr],
  \label{eq:loss-relative}
\end{equation}
where $\mathbf c_o$ is the object's symmetry centre and $\mathbf w_h$ the
wrist.

\paragraph{Overall objective.}
Stage~1 minimizes the sum of the object terms with unit weights.
Stages~2--3 minimize
$\mathcal L_{\mathrm{hand}}+\mathcal L_{\mathrm{init}}+\mathcal L_{\mathrm{rel}}$
plus the object terms, all with unit weights (\cref{tab:sup-losses}).
Neither the patch-to-joint attention weights nor the depth residual
receives an independent target; both are trained through
$\mathcal L_{\mathrm{depth}}$ and $\mathcal L_{\mathrm{scale}}^{\mathrm{hand}}$.
No consistency term couples the hand-conditioned and appearance scales.

\subsection{Evaluation Protocol and Checkpoint Selection}
\label{sec:sup-eval-protocol}

\paragraph{Evaluation Metrics.}
We adopt two complementary sets of evaluation metrics.

\textbf{Unified evaluation.}
We report the Average Distance of Model Points with
Symmetry (ADD-S), which measures the average nearest-neighbor
distance between reconstructed and ground-truth object
surfaces. We sample $1{,}000$ surface points uniformly
by area and report median ADD-S in millimeters.
ADD-S10 denotes the percentage of predictions whose ADD-S
falls below $10\%$ of the object diameter.
Object center error measures the Euclidean distance
between predicted and ground-truth object centers,
while rotation error measures their angular discrepancy
in degrees, accounting for valid object symmetries.
We additionally report the percentage of predictions
with rotation error exceeding $30^\circ$.
Scale error measures the relative discrepancy between
predicted and ground-truth metric scales, expressed
as a percentage. Hand error measures 3D hand-joint
reconstruction accuracy, while hand--object error
characterizes the accuracy of their relative
3D configuration. For generated templates,
we additionally evaluate ADD-S against the real
object surface to expose geometric mismatch.

\textbf{ARCTIC evaluation.}
Following the official ARCTIC protocol~\citep{ARCTIC},
we report Mean Per-Joint Position Error (MPJPE),
which evaluates root-relative hand-joint accuracy,
and Mean Relative-Root Position Error (MRRPE),
which measures errors in relative translations
between the right and left hands (r/l) and between
the right hand and object (r/o).
Contact Deviation (CDev) measures the separation
between reconstructed hand--object vertices at
ground-truth contact locations.
Motion Deviation (MDev) evaluates whether hand and
object vertices in stable contact move consistently
across consecutive frames.
Average Articulation Error (AAE) measures the
absolute error in the object's articulation angle.
Success Rate (SR) reports the percentage of object
vertices reconstructed within $5\%$ of the object
diameter. Finally, Acceleration Error (ACC)
measures discrepancies between predicted and
ground-truth vertex accelerations for the hands
and object, respectively.
Lower values indicate better performance for
all error metrics, whereas higher ADD-S10 and
SR indicate better reconstruction accuracy.

Unified evaluation uses fixed frame lists in which no frame shares
its recording with any training row, and test objects appear in no
training pool. For each object,
$1{,}000$ surface points are sampled uniformly with respect to
surface area. The same sampled points are used across methods
where applicable. ADD-S is reported in millimetres at the deployed
predicted scale. We additionally report ADD-S at ground-truth scale
and with an object-depth oracle (\cref{tab:sup-scale-sources})
to separate pose estimation from scale estimation, and ADD-S against
the real object surface to expose generated-to-real shape mismatch.

Rotation errors are evaluated using appearance-aware symmetries for
textured objects and geometric symmetries where appropriate.
Articulated objects are not symmetrized. Object splits are checked
for leakage at the image, frame, recording, and physical-object
levels. Unseen validation objects are used for checkpoint selection;
unseen test objects do not occur in any training pool.

We select the checkpoint with the lowest median ADD-S at
predicted scale on unseen rigid validation objects. All main quantitative results and
Stage~3 knockouts use the same checkpoint, selected after $4$M of the
$8$M Stage~3 samples.

For template-source comparisons, source-specific tables retain every
available frame. Strictly paired comparisons
are computed only on the intersection of the ground-truth and
generated frame lists. These two protocols are kept separate when
the source-specific frame counts differ.

Confidence intervals are $95\%$ percentile intervals of a bootstrap
over videos ($500$ resamples in the unified evaluation, $2{,}000$ in the
supplementary analyses). Differences between methods are paired: each
resample draws the same videos for both methods. Object-level intervals
resample objects instead of videos.

\section{Additional Quantitative Results and Diagnostics}
\label{sec:sup-results}

\subsection{ARCTIC Validation Coverage}
\label{sec:sup-arctic-coverage}

\Cref{tab:sup-arctic-coverage} reports the ARCTIC p2 validation metrics. The 31-sequence protocol excludes scissors for compatibility with the articulated-template protocol. The 34-sequence protocol includes
scissors using the stored-rigid asset representation.
To separate the training data from the model, the last column reports
HOPformer retrained on our training pool (the model of
\cref{sec:sup-rigid}) on the same $34$ sequences. It reaches an SR of
$76.9\%$, below both Prime-HOI ($95.3\%$) and HOPformer trained on
ARCTIC alone ($82.4\%$ in the main paper), so the larger pool alone
does not explain the gap. The main-paper validation rows of Prime-HOI
use ground-truth object boxes and hand boxes from ground-truth joints;
with detected boxes on the same $34$ sequences, Prime-HOI still reaches
an SR of $93.1\%$ (fourth column). The AmbiguousHands row of the main
paper is an entry of the official ARCTIC leaderboard without an
associated publication; its numbers are copied from the leaderboard.

\begin{table}[t]
  \centering
  \footnotesize
  \setlength{\tabcolsep}{7pt}
  \begin{tabular*}{0.85\columnwidth}{@{\extracolsep{\fill}}@{}lcccc@{}}
    \toprule
    & \multicolumn{3}{c}{Prime-HOI} & HOPformer \\
    \cmidrule(lr){2-4}\cmidrule(l){5-5}
    Boxes & GT & GT & detected & GT \\
    Metric & 31 seq. & 34 seq. & 34 seq. & 34 seq. \\
    \midrule
    MPJPE (mm)$\downarrow$ & 14.50 & 14.30 & 15.58 & 19.32 \\
    MRRPE r/l (mm)$\downarrow$ & 23.41 & 23.63 & 30.03 & 34.59 \\
    MRRPE r/o (mm)$\downarrow$ & 20.56 & 20.46 & 24.04 & 31.18 \\
    CDev (mm)$\downarrow$ & 20.17 & 19.99 & 25.35 & 35.81 \\
    MDev (mm)$\downarrow$ & 6.19 & 6.11 & 7.17 & 9.93 \\
    AAE ($^\circ$)$\downarrow$ & 3.19 & 3.43 & 4.57 & 6.39 \\
    SR (\%)$\uparrow$ & 96.71 & 95.26 & 93.10 & 76.92 \\
    \bottomrule
  \end{tabular*}
  \caption{\textbf{ARCTIC p2 validation coverage.}
  Both Prime-HOI protocols use the same final checkpoint and the
  official evaluation code. HOPformer is retrained on our training
  pool and evaluated on the frames of the main-paper comparison.
  Detected boxes: object and hand detectors instead of ground-truth boxes.}
  \label{tab:sup-arctic-coverage}
\end{table}

\subsection{Symmetry and Frame Randomization}
\label{sec:sup-symmetry}

We distinguish geometric symmetry from appearance-aware symmetry.
Geometric symmetries preserve object geometry, whereas
appearance-aware symmetries additionally preserve surface appearance.
This distinction prevents visually distinguishable configurations
from being treated as equivalent while retaining valid geometric
symmetries for untextured objects. Per-template group-consistency
checks and official annotations determine the valid equivalence
groups.

For coordinate-frame randomization, each template is re-aligned to
one of $24$ axis-aligned frames, and the complete prediction
pipeline is rerun without changing the image, hand input, or
checkpoint. Generated rigid templates are normally consumed in
their generator-native frames, so this test measures sensitivity
to coordinate conventions rather than performance under a single
canonical frame. We do not interpret this test as proof of full
coordinate-frame invariance.

\paragraph{Effect of appearance-aware symmetry.}
Compared with geometry-only symmetry supervision,
appearance-aware symmetry reduces HOT3D
pattern-flip errors from $13.5/21.1/55.1\%$
to $3.1/0/7.0\%$ (seen/unseen-val/unseen-test),
and DexYCB errors from $17.7/21.1\%$
to $9.9/13.3\%$ (unseen-val/unseen-test).
This comes with a $2$--$3$ point decrease
in ADD-S10 on third-person unseen sets,
but better penalizes appearance-inconsistent
flips.

\subsection{Rigid-Object Results by Dataset}
\label{sec:sup-rigid}

\Cref{tab:sup-rigid-adds10,tab:sup-rigid-metrics} provide a per-dataset comparison
between Prime-HOI and HOPformer, retrained on our
training pool. HOPformer receives metric object
meshes and object category labels, whereas
Prime-HOI uses templates without known physical
scale. Prime-HOI improves reconstruction accuracy
across all seen-object subsets, including the
articulated objects of ARCTIC. On unseen rigid
objects, the largest improvement is observed on
TACO, where ADD-S10 increases from $27.3\%$ to
$71.1\%$. The two methods achieve comparable
results on HOI4D, whose object instances share
category-specific canonical frames. Across all
$45$ unseen objects, Prime-HOI improves ADD-S10
from $37.8\%$ to $68.6\%$ and reduces median
object-center error from $50.2$ to $25.8$\,mm. The improvement remains when objects are
weighted equally rather than by their frame
counts. Prime-HOI improves object-averaged
ADD-S10 by $26.1$ percentage points
(95\% CI $[14.4,37.6]$), with higher accuracy
on $33$ of the $45$ unseen objects.
These results illustrate the benefits of
template-conditioned localization across
objects with diverse coordinate conventions.

\begin{table*}[t]
  \centering
  \footnotesize
  \setlength{\tabcolsep}{14pt}
  \resizebox{\textwidth}{!}{%
  \begin{tabular}{@{}llrrccr@{}}
    \toprule
    Evaluation set & Dataset & Objects & Frames / videos
    & HOPformer & Ours & $\Delta$ [95\% CI] \\
    \midrule
    \emph{Seen objects}
      & ARCTIC & 11 & 1{,}759 / 31 & 84.5 & \textbf{94.0}
      & $-9.4$ [$-14.6,-4.2$] \\
      & HOT3D & 26 & 2{,}718 / 52 & 28.4 & \textbf{81.0}
      & $-52.6$ [$-61.8,-43.2$] \\
      & TACO & 69 & 6{,}660 / 112 & 30.2 & \textbf{96.2}
      & $-66.0$ [$-72.9,-58.9$] \\
      & \emph{All} & 106 & 11{,}137 / 195 & 38.4 & \textbf{92.2}
      & $-53.8$ [$-59.6,-48.0$] \\
    \midrule
    \emph{Unseen objects (test)}
      & HOI4D (rigid) & 14 & 1{,}642 / 29 & \textbf{76.7} & 72.4
      & $+4.3$ [$-3.8,+14.1$] \\
      & HOT3D & 3 & 697 / 12 & 16.9 & \textbf{42.6}
      & $-25.7$ [$-55.7,+5.0$] \\
      & TACO & 28 & 4{,}679 / 78 & 27.3 & \textbf{71.1}
      & $-43.7$ [$-52.3,-35.1$] \\
      & \emph{All} & 45 & 7{,}018 / 119 & 37.8 & \textbf{68.6}
      & $-30.7$ [$-38.3,-22.9$] \\
    \bottomrule
  \end{tabular}
  }%
  \caption{\textbf{ADD-S10 (\%) by dataset.} ARCTIC objects are articulated; all others are rigid. $\Delta$ denotes HOPformer minus Ours in
  percentage points; negative values favor Ours. The 95\% confidence
  intervals are paired bootstrap intervals over videos. The seen set of the main paper (Tabs.~2 and~3) consists of these $11{,}137$
  frames, including the $1{,}759$ ARCTIC frames.}
  \label{tab:sup-rigid-adds10}
\end{table*}

\begin{table*}[t]
  \centering
  \scriptsize
  \setlength{\tabcolsep}{14pt}
  \resizebox{\textwidth}{!}{%
  \begin{tabular}{@{}llcccccc@{}}
    \toprule
    Evaluation set & Dataset
    & \shortstack{ADD-S\\(mm)}
    & \shortstack{Centre\\(mm)}
    & \shortstack{Rotation\\($^\circ$)}
    & \shortstack{Rot. $>30^\circ$\\(\%)}
    & \shortstack{Hand--object\\(mm)}
    & \shortstack{Hand\\(mm)} \\
    \midrule
    \emph{Seen objects}
      & ARCTIC & 14.2 / \textbf{9.7} & 25.7 / \textbf{15.1}
      & 7.8 / \textbf{2.1} & 9.7 / \textbf{1.3}
      & 25.1 / \textbf{17.0} & 26.9 / \textbf{19.1} \\
      & HOT3D & 28.3 / \textbf{9.1} & 45.0 / \textbf{15.3}
      & 36.2 / \textbf{4.1} & 55.8 / \textbf{5.1}
      & 43.5 / \textbf{13.6} & 40.3 / \textbf{18.0} \\
      & TACO & 42.7 / \textbf{7.5} & 69.1 / \textbf{11.7}
      & 26.5 / \textbf{4.2} & 47.0 / \textbf{3.7}
      & 74.2 / \textbf{15.3} & 31.1 / \textbf{15.4} \\
      & \emph{All} & 30.2 / \textbf{8.2} & 52.5 / \textbf{12.7}
      & 22.4 / \textbf{3.8} & 43.3 / \textbf{3.7}
      & 50.4 / \textbf{15.2} & 31.8 / \textbf{16.3} \\
    \midrule
    \emph{Unseen objects (test)}
      & HOI4D (rigid) & \textbf{12.9} / 13.9 & 27.1 / \textbf{26.6}
      & \textbf{6.7} / 7.7 & \textbf{7.2} / 17.2
      & 21.8 / \textbf{21.2} & 20.5 / \textbf{19.7} \\
      & HOT3D & 29.3 / \textbf{22.2} & 45.4 / \textbf{26.9}
      & 75.6 / \textbf{29.7} & 83.5 / \textbf{49.4}
      & 41.4 / \textbf{24.5} & 26.7 / \textbf{12.4} \\
      & TACO & 44.8 / \textbf{17.3} & 70.1 / \textbf{25.2}
      & 58.2 / \textbf{13.1} & 66.1 / \textbf{33.5}
      & 74.8 / \textbf{23.7} & 22.4 / \textbf{19.0} \\
      & \emph{All} & 31.1 / \textbf{16.6} & 50.2 / \textbf{25.8}
      & 36.4 / \textbf{12.8} & 54.0 / \textbf{31.2}
      & 58.4 / \textbf{23.4} & 22.4 / \textbf{18.4} \\
    \bottomrule
  \end{tabular}
  }%
  \caption{\textbf{Geometric and hand--object errors by dataset.}
  Each entry is reported as HOPformer / Ours; lower is better.
  All errors are medians except the rotation failure rate. Rotation
  errors use the geometric symmetry group of each object for both
  methods, so they differ slightly from the appearance-aware values of
  the unified evaluation. Centre is the distance between the predicted
  and true object centres; Hand--object is the error of the object
  centre relative to the hand root.}
  \label{tab:sup-rigid-metrics}
\end{table*}

\paragraph{HOPformer retraining.}
We use the official implementation, pretrained
weights, and optimization settings, adapting
the data loader to our training pool.
The egocentric training stage uses $16$M
samples, with checkpoint selection following
the same unseen-validation criterion as
Prime-HOI. Evaluating the official ARCTIC
checkpoint through our pipeline gives a
median ADD-S of $13.5$\,mm and a rotation
error of $2.4^\circ$.

HOPformer performs particularly well on
HOI4D, where instances within each category
share a consistent canonical frame.
Prime-HOI instead establishes correspondences
directly with the supplied template, allowing
object localization across different
template coordinate conventions.

\subsection{Comparison with Object Pose Estimators on Unseen Objects}
\label{sec:sup-pose-baselines}

In \Cref{tab:sup-pose-baselines} 
We compare Prime-HOI with MegaPose and
FoundationPose on the unseen-test rigid set,
using the same $7{,}018$ frames from $45$
objects and the unified evaluation metrics.
Both pose estimators receive ground-truth
metric meshes, whereas Prime-HOI receives
unscaled templates. All methods process
individual frames independently. MegaPose uses its released RGB model.
For FoundationPose, we obtain monocular depth
from MoGe-2 and object masks from SAM~2,
prompted by the ground-truth object boxes.
We evaluate several metric depth sources:
the original MoGe-2 prediction, depth calibrated
using WiLoR hands, depth calibrated using our
refined hands, and an oracle using ground-truth
object depth. Hand-based calibration is
performed either per video or per frame. The results highlight the importance of metric
depth in egocentric manipulation. FoundationPose
achieves $7.9\%$ ADD-S10 with the original
MoGe-2 depth and $27.3\%$ after calibration
using WiLoR. Replacing WiLoR with our refined
hands improves ADD-S10 to $52.6\%$ with
per-frame calibration. The ground-truth depth
oracle further improves performance to $74.2\%$. The refined hands therefore provide a useful
metric reference beyond the Prime-HOI
reconstruction framework itself. By integrating
this reference with template-conditioned
localization and learned object depth
estimation, Prime-HOI achieves $65.5\%$
ADD-S10 under the same ground-truth object
box and detected hand box protocol, without
requiring a metric object mesh. The improvement is particularly pronounced
on HOI4D and TACO, while the pose estimators
perform better on the smaller HOT3D subset.
With equal weighting across physical objects,
Prime-HOI improves ADD-S10 over FoundationPose
calibrated with our refined hands by $16.2$
percentage points (95\% CI $[7.8,24.5]$).

\begin{table*}[t]
  \centering
  \footnotesize
  \setlength{\tabcolsep}{5pt}
  \resizebox{\textwidth}{!}{%
  \begin{tabular}{@{}lllccccr@{}}
    \toprule
    Method & Object input & Metric depth source
    & \shortstack{ADD-S10\\(\%)$\uparrow$}
    & \shortstack{ADD-S\\(mm)$\downarrow$}
    & \shortstack{Centre\\(mm)$\downarrow$}
    & \shortstack{HOI4D / HOT3D / TACO\\ADD-S10 (\%)}
    & $\Delta$ [95\% CI] \\
    \midrule
    MegaPose~\citep{MegaPose}
      & metric mesh & -- (RGB only)
      & 29.2 & 49.1 & 80.0 & 19.9 / 49.6 / 29.4
      & $-36.4$ [$-44.3,-27.5$] \\
    FoundationPose~\citep{FoundationPose}
      & metric mesh & MoGe-2, native metric scale
      & 7.9 & 127.7 & 178.4 & 19.7 / 5.2 / 4.2
      & $-57.6$ [$-64.4,-50.5$] \\
    FoundationPose
      & metric mesh & MoGe-2, WiLoR hands (per video)
      & 27.3 & 50.8 & 80.4 & 23.8 / 57.2 / 24.0
      & $-38.3$ [$-45.8,-30.6$] \\
    FoundationPose
      & metric mesh & MoGe-2, our hands (per video)
      & 48.0 & 24.9 & 44.6 & 45.1 / 57.8 / 47.6
      & $-17.5$ [$-24.0,-10.8$] \\
    FoundationPose
      & metric mesh & MoGe-2, our hands (per frame)
      & 52.6 & 22.5 & 41.3 & 48.4 / \textbf{58.4} / 53.2
      & $-13.0$ [$-19.5,-6.2$] \\
    \textbf{Prime-HOI}
      & unscaled template & hand anchor
      & \textbf{65.5} & \textbf{18.0} & \textbf{28.1}
      & \textbf{71.6} / 44.0 / \textbf{66.6} & \\
    \midrule
    \textit{FoundationPose (oracle)}
      & \textit{metric mesh} & \textit{MoGe-2, GT depth scale}
      & \textit{74.2} & \textit{10.0} & \textit{20.2}
      & \textit{90.4 / 94.8 / 65.5}
      & $+8.7$ [$+0.8,+16.3$] \\
    \bottomrule
  \end{tabular}%
  }
  \caption{\textbf{Comparison with object pose estimators on
  unseen-test rigid objects.} All methods use ground-truth
  object boxes; hand boxes for WiLoR and Prime-HOI come from a hand
  detector, for which Prime-HOI obtains $65.5\%$ ADD-S10
  ($68.6\%$ with the ground-truth-joint hand crops of the unified
  evaluation). ADD-S and centre errors are medians. $\Delta$ is the
  ADD-S10 difference to Prime-HOI in percentage points with a
  paired $95\%$ bootstrap interval over videos. Frames without a
  valid pose count as failures ($4.2\%$ for the oracle row, $0.4\%$
  for native MoGe-2 depth, below $0.5\%$ otherwise). Best deployable results are in bold; the
  oracle row uses ground-truth depth.}
  \label{tab:sup-pose-baselines}
\end{table*}

\subsection{ADD on Asymmetric Objects}
\label{sec:sup-add}
We complement ADD-S with ADD and
symmetry-aware rotation metrics to examine
reconstruction accuracy on objects with
different symmetry properties.
Among the $45$ unseen-test objects, $28$
are asymmetric and $17$ have non-trivial
appearance-aware symmetry groups.
These groups are determined from object
annotations and template geometry,
independently of model predictions. Under the standard ADD(-S)10 metric,
Prime-HOI improves over HOPformer and
MegaPose by $26.9$ and $26.8$ percentage
points, respectively. On asymmetric objects,
Prime-HOI achieves $29.0\%$ ADD10, compared
with $9.4\%$ for HOPformer and $7.6\%$
for MegaPose. Prime-HOI also produces fewer large rotation
errors across both symmetry groups.
The remaining orientation errors on
asymmetric objects highlight rotation
estimation as an important direction for
further improving template-based localization. FoundationPose is omitted from the ADD
comparison because the stored predictions
contain ADD-S and object-center estimates,
but not the rotations required to recompute
ADD.

\begin{table}[t]
  \centering
  \scriptsize
  \setlength{\tabcolsep}{2pt}
  \begin{tabular*}{0.85\columnwidth}{@{\extracolsep{\fill}}@{}lcccccc@{}}
    \toprule
    & \multicolumn{2}{c}{All ($45$ obj.)} & \multicolumn{2}{c}{Asym.\ ($28$ obj.)} & \multicolumn{2}{c}{Sym.\ ($17$ obj.)} \\
    \cmidrule(lr){2-3}\cmidrule(lr){4-5}\cmidrule(l){6-7}
    Method & ADD-S10 & ADD(-S)10 & ADD10 & Rot.$>30^\circ$ & ADD-S10 & Rot.$>30^\circ$ \\
    \midrule
    HOPformer & 37.2 & 18.9 & 9.4 & 56.4 & 34.1 & 51.9 \\
    MegaPose & 28.4 & 19.0 & 7.6 & 78.3 & 37.3 & 68.2 \\
    Prime-HOI & \textbf{68.6} & \textbf{45.8} & \textbf{29.0} & \textbf{41.4} & \textbf{72.8} & \textbf{21.3} \\
    \bottomrule
  \end{tabular*}
  \caption{\textbf{ADD and symmetry-aware rotation (\%) on unseen-test
  objects} ($4{,}326$ asymmetric and $2{,}692$ symmetric frames).
  Both baselines receive the metric mesh. ADD-S10 is recomputed on the
  same surface samples for all methods and differs from the other
  tables by less than one point.}
  \label{tab:sup-add}
\end{table}

\subsection{Analysis of Mutual Priming}
\label{sec:sup-stage3-ablations}

We examine how hand and object information
contributes to joint metric reconstruction.
\Cref{tab:sup-stage3} complements the retrained
component ablations in the main paper with
inference-time interventions on the final
Stage~3 model.

We selectively mask cross-modal attention
to examine the information flow between
the two streams. Masking hand keys for
object queries removes hand-to-object
feature exchange while retaining the
explicit hand-depth anchor. Conversely,
masking object keys for hand queries
removes object context from hand refinement.

On unseen rigid objects, removing
hand-to-object feature exchange reduces
ADD-S10 from $68.6\%$ to $65.6\%$.
Removing object context from the hand
stream has a more pronounced effect:
the absolute hand error increases from
$18.4$ to $35.9$\,mm, while object
ADD-S10 decreases to $44.4\%$.
Similar trends are observed with
generated rigid templates.

Hand refinement improves absolute hand
localization across all evaluation sets.
The median root-depth errors of the initial
WiLoR predictions are $40.1$, $72.9$,
$55.1$, and $84.7$\,mm on seen objects,
unseen rigid objects, unseen objects with
generated templates, and unseen articulated
objects, respectively. After refinement,
these errors decrease to $12.0$, $13.2$,
$10.7$, and $13.0$\,mm.

The improvement in hand localization
also benefits metric object reconstruction.
On unseen rigid objects, using the initial
WiLoR joints as the metric reference yields
$48.9\%$ ADD-S10, compared with $68.6\%$
using the refined hands. Substituting
ground-truth hands further improves
ADD-S10 to $70.7\%$.

These results illustrate the complementary
roles of hands and objects in Prime-HOI:
object context helps localize the hand,
while refined hand geometry provides a
more reliable metric reference for object
reconstruction. This interplay connects
bidirectional feature exchange with
hand-anchored metric scale recovery.
We further examine the latter mechanism
in \cref{sec:sup-mechanism}.

\begin{table*}[t]
  \centering
  \scriptsize
  \setlength{\tabcolsep}{12pt}
  \resizebox{\textwidth}{!}{%
  \begin{tabular}{@{}llccccc@{}}
    \toprule
    Set (ego) & Variant
    & ADD-S10 (\%)$\uparrow$
    & ADD-S (mm)$\downarrow$
    & Scale (\%)$\downarrow$
    & Hand (mm)$\downarrow$
    & CDev (mm)$\downarrow$ \\
    \midrule
    \emph{Seen}
      & Full model & 92.2 & 8.16 & 1.84 & 16.27 & 14.85 \\
      & Obj.\ queries: no hand keys & 91.1 & 8.68 & 2.09 & 16.23 & 15.56 \\
      & Obj.\ queries: GT hands & 95.1 & 7.75 & 2.27 & -- & -- \\
      & Hand queries: no object keys & 48.3 & 24.70 & 8.07 & 27.79 & 45.36 \\
      & Object reads unrefined WiLoR hands & 70.3 & 13.51 & 3.27 & 16.27 & 27.13 \\
      & Appearance scale, no hand anchor & 94.5 & 6.71 & 0.46 & 16.27 & 18.22 \\
    \midrule
    \emph{Unseen test}
      & Full model & 68.6 & 16.62 & 5.70 & 18.44 & 25.31 \\
      & Obj.\ queries: no hand keys & 65.6 & 17.57 & 5.63 & 18.40 & 26.28 \\
      & Obj.\ queries: GT hands & 70.7 & 14.04 & 5.76 & -- & -- \\
      & Hand queries: no object keys & 44.4 & 27.95 & 7.26 & 35.86 & 51.06 \\
      & Object reads unrefined WiLoR hands & 48.9 & 25.30 & 6.03 & 18.44 & 47.23 \\
      & Appearance scale, no hand anchor & 34.6 & 47.27 & 10.30 & 18.44 & 60.38 \\
    \midrule
    \emph{Unseen test, generated}
      & Full model & 67.2 & 18.00 & 5.93 & 15.49 & 32.01 \\
      & Obj.\ queries: no hand keys & 65.2 & 17.54 & 5.95 & 15.42 & 30.61 \\
      & Obj.\ queries: GT hands & 73.1 & 16.13 & 5.70 & -- & -- \\
      & Hand queries: no object keys & 39.9 & 31.08 & 8.71 & 28.93 & 56.75 \\
      & Object reads unrefined WiLoR hands & 47.2 & 23.77 & 5.18 & 15.49 & 48.51 \\
      & Appearance scale, no hand anchor & 32.1 & 52.91 & 15.29 & 15.49 & 96.97 \\
    \bottomrule
  \end{tabular}
  }%

\caption{
    \textbf{Analysis of mutual priming in the
    final Stage-3 model.}
    All variants are evaluated on identical
    frame lists within each set, without
    retraining. Cross-modal attention masks
    selectively remove hand-to-object or
    object-to-hand feature exchange.
    The object-to-hand mask is applied only
    during evaluation.
    The last two variants modify the metric
    reference used by the object branch
    while retaining the full model's hand
    predictions.
    Ground-truth hand substitution is
    evaluated only on object reconstruction
    metrics. Lower is better except for
    ADD-S10.
}
\label{tab:sup-stage3}

  \label{tab:sup-stage3}
\end{table*}

\subsection{Retrained Ablations with All Metrics}
\label{sec:sup-ablation-full}

\Cref{tab:sup-ablation-full} provides the complete results of the component ablations reported in the
main paper. Each variant is independently
trained from Stage~1 through Stage~3,
with the corresponding component disabled
during both training and evaluation.
We retain the training schedules, global
batch sizes, and sample budgets of the
final model: $16.8$M and $8$M samples
for Stages~1 and~2, respectively, and
an $8$M-sample cosine schedule for Stage~3.
All variants are evaluated at the same
Stage~3 checkpoint position, after $4$M
samples. Each ablation is trained once,
using two GPUs per stage.
The results highlight the complementary
contributions of hand-anchored scale recovery
and bidirectional hand--object reasoning.
Removing the hand anchor increases unseen
rigid scale error from $5.7\%$ to $10.3\%$
and median ADD-S from $16.6$ to
$34.4$\,mm. A similar degradation is
observed for generated rigid templates
and unseen articulated objects.
The appearance-based variant performs well
on familiar objects, achieving a scale
error of $0.52\%$ on the seen set.
Its substantially larger error on unseen
instances illustrates the benefit of an
interaction-derived metric reference
when object dimensions differ from
those encountered during training.
Bidirectional reasoning improves both
hand reconstruction and object localization,
with particularly pronounced improvements
on unseen articulated objects. Hinge-aware
PnP further improves articulated reconstruction
by explicitly modeling relative part motion.
The paired bootstrap intervals characterize
variation across evaluation videos.
Each ablation is trained once, so these
intervals do not include variability
across independent training runs.

\begin{table*}[t]
  \centering
  \scriptsize
  \setlength{\tabcolsep}{8pt}
  \resizebox{\textwidth}{!}{%
  \begin{tabular}{@{}lcccccccccccc@{}}
    \toprule
    & \multicolumn{2}{c}{Seen} & \multicolumn{4}{c}{Unseen rigid (test)} & \multicolumn{2}{c}{Unseen generated} & \multicolumn{4}{c}{Unseen articulated (CAD)} \\
    \cmidrule(lr){2-3}\cmidrule(lr){4-7}\cmidrule(lr){8-9}\cmidrule(l){10-13}
    Variant & ADD-S & ADD-S10 & ADD-S & ADD-S10 & Scale & Hand & ADD-S & ADD-S10 & ADD-S & ADD-S10 & Rot. & Joint \\
    & (mm) & (\%) & (mm) & (\%) & (\%) & (mm) & (mm) & (\%) & (mm) & (\%) & ($^\circ$) & ($^\circ$) \\
    \midrule
    Full model & 8.2 & 92.2 & \textbf{16.6} & \textbf{68.6} & \textbf{5.7} & 18.4 & \textbf{18.0} & \textbf{67.2} & \textbf{14.2} & \textbf{93.4} & \textbf{4.9} & \textbf{6.1} \\
    w/o Bidirectional & 9.4 & 90.7 & 21.1 & 58.5 & 6.6 & 32.3 & 19.5 & 66.4 & 28.2 & 65.2 & 5.7 & 6.6 \\
    w/o Hand Anchor & \textbf{6.4} & \textbf{95.1} & 34.4 & 36.1 & 10.3 & \textbf{17.5} & 25.4 & 47.9 & 36.1 & 51.5 & 8.2 & 11.1 \\
    w/o Hinge-PnP & 8.0 & 90.6 & 18.4 & 61.6 & 7.3 & 19.5 & 22.1 & 65.2 & 18.3 & 75.6 & 11.4 & 42.4 \\
    \bottomrule
  \end{tabular}
  }%
    \caption{\textbf{Full-budget component ablations.}
    All variants are independently trained through
    the three-stage schedule. Without the hand anchor,
    median scale error increases from $0.52\%$ on
    seen objects to $10.32\%$ on unseen objects.
    Scale: relative scale error; Hand: absolute
    hand error; Rot.: rotation error;
    Joint: articulation-angle error.}
  \label{tab:sup-ablation-full}
\end{table*}

\subsection{Template-Frame Sensitivity}
\label{sec:sup-frame-sensitivity}
We further evaluate template-conditioned
reconstruction under arbitrary changes
of the template coordinate frame.
Unlike the axis-aligned frame augmentation
used during training, this experiment
applies a uniformly sampled 3D rotation
to each unseen rigid template and maps
the predicted pose back to its original
coordinate system. We repeat the experiment
with three random seeds. As reported in Table 12, arbitrary frame
rotations primarily affect orientation
estimation. With ground-truth templates,
ADD-S10 decreases from $68.6\%$ to
$54.7$--$60.8\%$, accompanied by an
increase in rotation error. In contrast, median scale error remains
within $5.4$--$6.2\%$, compared with
$5.7\%$ in the original template frame.
This relative stability is consistent
with our separation of template-space
localization and hand-anchored metric
scale recovery. Generated rigid templates exhibit greater
orientation variability: on the paired
evaluation frames, the proportion of
rotation errors above $30^\circ$ is
$52.7\%$ with generated templates and
$37.7\%$ with ground-truth templates.
Improving orientation estimation under
arbitrary template-frame changes remains
an important direction for template-based
reconstruction.

\begin{table}[t]
  \centering
  \scriptsize
  \setlength{\tabcolsep}{2.8pt}
  \begin{tabular*}{0.85\columnwidth}{@{\extracolsep{\fill}}@{}lcccccc@{}}
    \toprule
    & \multicolumn{4}{c}{GT templates} & \multicolumn{2}{c}{Generated} \\
    \cmidrule(lr){2-5}\cmidrule(l){6-7}
    Template frame & ADD-S10 & Rot. & Rot.$>30^\circ$ & Scale & ADD-S10 & Rot. \\
    \midrule
    As provided & 68.6 & 12.8 & 31.4 & 5.7 & 67.2 & 33.1 \\
    Random SO(3), seed 0 & 60.8 & 42.3 & 55.9 & 6.1 & 56.5 & 77.2 \\
    Random SO(3), seed 1 & 57.0 & 27.1 & 47.8 & 6.2 & 67.4 & 36.3 \\
    Random SO(3), seed 2 & 54.7 & 46.3 & 59.5 & 5.4 & 64.1 & 42.6 \\
    \bottomrule
  \end{tabular*}
  \caption{\textbf{Arbitrary template frames} (unseen test; ADD-S10 and Rot.$>30^\circ$ in \%, medians in degrees and \%).
  All drops with GT templates and the seed-0 drop with generated templates have paired 95\% intervals that exclude zero.}
  \label{tab:sup-so3}
\end{table}

\subsection{Runtime}
\label{sec:sup-runtime}

On one NVIDIA A800 GPU with batch size $1$, the DINOv2 encoder takes
$14$\,ms and the joint model (WiLoR initialization, MoT trunk, hand
refinement, correspondences, PnP or hinge-PnP, and the hand-anchored
scale) takes $135$\,ms per frame (medians over $300$ unseen-test
frames). Template tokens are computed once per object and are not
included.

\section{Further Analysis of Metric Scale Recovery}
\label{sec:sup-mechanism}

We further investigate the role of the interacting
hand in metric scale recovery and its contribution
to generalization across object instances.
We compare alternative metric references under
a fixed template-space pose, examine reconstruction
across different physical object sizes, and analyze
the relationship between hand geometry and metric
object placement. We also retrain simplified depth
readouts to study the contributions of joint
aggregation and patch-dependent depth correction.
Unless otherwise stated, experiments use the
unseen-test rigid set ($7{,}018$ frames from
$45$ objects) under the unified evaluation protocol.

\subsection{Analysis of Metric References}
\label{sec:sup-mech-diag}

\paragraph{Alternative sources of metric scale.}
We first examine the contribution of hand-derived
metric information by fixing the template-space
PnP pose predicted by Prime-HOI and varying only
the scale estimate. This allows us to compare
different metric references under the same
geometric localization.

As shown in \cref{tab:sup-scale-sources},
hand-conditioned depth achieves $68.6\%$ ADD-S10
with a median scale error of $5.7\%$.
Appearance-based scale estimation and the
category-mean size prior yield $34.7\%$ and
$25.7\%$ ADD-S10, with corresponding scale errors
of $10.3\%$ and $13.9\%$.
The category prior uses the mean physical size
of training objects within each category, or
the dataset mean for HOT3D objects without
category labels.

Hand-derived metric information also improves
scale estimates obtained from monocular depth.
Calibrating MoGe-2 depth with our refined hands
increases ADD-S10 from $10.9\%$ to $54.8\%$.
Prime-HOI achieves a further improvement by
learning the depth relationships between hand
joints and object surfaces rather than directly
calibrating an external depth prediction.

The quality of these relationships is important.
Using the median hand-joint depth or the wrist
depth directly as object depth gives $38.9\%$
and $6.6\%$ ADD-S10, respectively.
Removing the per-patch depth residual also
reduces ADD-S10 to $36.3\%$.
These comparisons highlight the benefit of
estimating object surface depths relative to
the hand rather than assuming a common depth
for the entire interaction.

Hand refinement further improves the metric
reference: using the initial WiLoR joints yields
$48.9\%$ ADD-S10, compared with $68.6\%$ using
the refined hands and $70.7\%$ using ground-truth
hands. The appearance-based fallback is not
selected on evaluation frames with valid hand
observations.

\begin{table}[H]
  \centering
  \scriptsize
  \setlength{\tabcolsep}{5pt}
  \begin{tabular*}{0.85\columnwidth}{@{\extracolsep{\fill}}@{}lccc@{}}
    \toprule
    Scale source (same PnP pose)
      & ADD-S10 & ADD-S & Scale \\
      & (\%)$\uparrow$
      & (mm)$\downarrow$
      & (\%)$\downarrow$ \\
    \midrule
    Hand-conditioned depth (ours)
      & \textbf{68.6} & \textbf{16.6} & \textbf{5.7} \\
    \quad anchored on GT hands (oracle)
      & 70.7 & 14.0 & 5.8 \\
    \quad anchored on unrefined WiLoR hands
      & 48.9 & 25.3 & 6.0 \\
    Ground-truth scale (oracle)
      & 62.7 & 16.7 & 0.0 \\
    Object-depth oracle (median surface depth)
      & 91.1 & 8.1 & 3.8 \\
    MoGe-2 depth, native metric scale
      & 10.9 & 94.9 & 17.3 \\
    MoGe-2 depth $\times$ WiLoR ratio (per video)
      & 35.9 & 36.8 & 9.2 \\
    MoGe-2 depth $\times$ refined-hand ratio (per frame)
      & 54.8 & 23.6 & 7.5 \\
    Readout: attention, no per-patch residual
      & 36.3 & 34.1 & 9.9 \\
    Readout: median joint depth as object depth
      & 38.9 & 33.2 & 10.0 \\
    Readout: wrist depth as object depth
      & 6.6 & 90.1 & 18.9 \\
    Appearance scale (no hand)
      & 34.7 & 47.2 & 10.3 \\
    Category-mean training size
      & 25.7 & 67.3 & 13.9 \\
    \bottomrule
  \end{tabular*}
  \caption{
    \textbf{Alternative metric scale estimates
    with a fixed PnP pose.}
    All variants use the final model's
    template-space pose without retraining.
    MoGe-2 scales are obtained from the median
    depth ratio over visible posed-template samples.
    The hand-conditioned and appearance-based
    results agree with \cref{tab:sup-stage3}
    within $0.1$ percentage points in ADD-S10.
    Oracle variants use ground-truth information.
    Bold indicates the best non-oracle result.
  }
  \label{tab:sup-scale-sources}
\end{table}

\paragraph{Generalization across physical object sizes.}
An interaction-derived metric reference is
particularly useful when an object's physical
dimensions differ from familiar category sizes.
To examine this property, we divide unseen-test
frames into three groups according to the
deviation of the object's true size from the
corresponding training category mean.

As reported in \cref{tab:sup-size-buckets},
the category-mean prior provides an accurate
estimate for objects whose physical sizes are
close to the category mean.
Its error, however, increases substantially
as the size deviation grows.
For the group with the largest deviations,
the category-mean prior and appearance-based
estimation yield median scale errors of
$32.2\%$ and $17.0\%$, respectively.
In comparison, hand-anchored scale recovery
maintains a substantially lower error of
$7.8\%$.

The increasing advantage of hand-anchored
estimation illustrates its ability to adapt
to instance-specific physical dimensions
rather than relying primarily on familiar
object sizes.

\begin{table}[H]
  \centering
  \scriptsize
  \setlength{\tabcolsep}{7pt}
  \begin{tabular*}{0.85\columnwidth}{@{\extracolsep{\fill}}@{}lcccc@{}}
    \toprule
    Size deviation
      & Frames & Ours & Appearance & Category mean \\
    \midrule
    Small (median $2.7\%$)
      & 2{,}029 & 3.9 & 5.8 & \textbf{2.7} \\
    Medium (median $11.8\%$)
      & 2{,}073 & \textbf{5.0} & 16.1 & 10.5 \\
    Large (median $39.5\%$)
      & 2{,}219 & \textbf{7.8} & 17.0 & 32.2 \\
    \bottomrule
  \end{tabular*}
  \caption{
    \textbf{Metric scale recovery across
    physical object sizes.}
    Median scale error (\%) across terciles of
    $|\log(s/\bar s_{\mathrm{cat}})|$, measuring
    the deviation of the true object size from
    its training category mean.
    Only unseen-test rigid frames with available
    category information are included.
  }
  \label{tab:sup-size-buckets}
\end{table}

\paragraph{Frame-wise scale and metric placement.}
Although an object's physical size remains
constant throughout an interaction, its
frame-wise scale estimates also depend on
the accuracy of template-space localization.
We examine this relationship by replacing
the predicted scale of each frame with the
median scale of its video.

The frame-wise estimates exhibit a median
within-video coefficient of variation of
$2.6\%$. Using a constant scale per video
reduces median scale error from $5.7\%$
to $5.2\%$, while ADD-S10 decreases from
$68.6\%$ to $62.7\%$ (difference $-5.9$
percentage points, 95\% CI $[-8.3,-3.5]$).
Using the ground-truth physical scale with
the predicted PnP pose similarly yields
$62.7\%$ ADD-S10.

These results suggest that frame-wise scale
recovery partly compensates for depth errors
in the template-space translation.
Accurate physical size and accurate metric
placement are therefore related but distinct
aspects of reconstruction.

To further examine the role of metric depth,
we retain the predicted PnP pose and construct
an object-depth oracle by aligning the median
depth of the posed template surface with the
ground-truth object-surface depth.
This improves ADD-S10 to $91.1\%$ and reduces
median ADD-S to $8.1$\,mm
(\cref{tab:sup-scale-sources}).

For reference, FoundationPose with
ground-truth depth calibration achieves
$74.2\%$ ADD-S10 under its own oracle
protocol. The two settings differ in their
pose estimators, depth calibration, and
training domains.
The improvement over our predicted scale
highlights metric depth estimation as an
important direction for further improving
reconstruction with the estimated
template-space pose.

\paragraph{Sensitivity to hand depth.}
The hand-conditioned depth formulation
transfers the metric reference from hand
joints to object surfaces.
For fixed attention weights, depth residuals,
and template-space geometry, multiplying
all input joint depths $z_j$ by a factor $k$
gives
\begin{equation}
    \hat d_p^{(k)} = k\hat d_p,
    \qquad
    \hat s_h^{(k)} = k\hat s_h.
\end{equation}
The direct perturbation experiment in
\cref{tab:sup-equiv} confirms this expected
property of the scale readout.
Perturbing the anchor depths by $\pm10\%$
reduces ADD-S10 by approximately $43$--$59$
percentage points, illustrating the importance
of an accurate metric reference.

We further perturb the initial WiLoR hand
positions along their viewing rays while
keeping their physical size unchanged,
and evaluate the complete model.
Hand refinement attenuates the injected
depth variation, with a response slope
of $0.37$, corresponding to a reduction
of approximately $63\%$.
The recovered object scale responds with
a smaller slope of $0.27$.

Together, these experiments characterize
the relationship between hand depth and
object scale, as well as the contribution
of hand refinement to the stability of
the metric reference.

\begin{table}[H]
  \centering
  \scriptsize
  \setlength{\tabcolsep}{8pt}
  \begin{tabular*}{0.85\columnwidth}{@{\extracolsep{\fill}}@{}lccccc@{}}
    \toprule
    $k$ & 0.8 & 0.9 & 1.0 & 1.1 & 1.25 \\
    \midrule
    \multicolumn{6}{@{}l}{
      \emph{Anchor depths $z_j \times k$}} \\
    Scale ratio $\hat s_k/\hat s_1$
      & 0.800 & 0.900 & 1 & 1.100 & 1.250 \\
    ADD-S10 (\%)
      & 0.2 & 9.3 & 68.6 & 25.7 & 2.7 \\
    \midrule
    \multicolumn{6}{@{}l}{
      \emph{WiLoR initialization moved by $k$}} \\
    Refined root depth ratio
      & 0.897 & 0.956 & 1 & 1.041 & 1.055 \\
    Scale ratio $\hat s_k/\hat s_1$
      & 0.947 & 0.978 & 1 & 1.029 & 1.068 \\
    ADD-S10 (\%)
      & 28.5 & 50.9 & 68.6 & 60.3 & 31.3 \\
    Hand root depth error (mm)
      & 56.0 & 29.3 & 13.2 & 28.7 & 40.8 \\
    \bottomrule
  \end{tabular*}
  \caption{
    \textbf{Sensitivity to hand depth.}
    Inference-time perturbations of the metric
    anchor and the WiLoR initialization on
    unseen-test rigid objects.
    Ratios are medians over frames.
    For direct anchor perturbation, the 10th
    and 90th percentiles coincide with the median.
  }
  \label{tab:sup-equiv}
\end{table}

\paragraph{Hand refinement across object sizes.}
Since hand geometry provides the metric
reference for object reconstruction, we
further examine how joint hand--object
reasoning affects hand localization across
different object sizes.

Using the size groups defined in
\cref{tab:sup-size-buckets}, the full model
maintains a median hand root-depth error
between $13.6$ and $15.6$\,mm.
In comparison, the retrained variant without
bidirectional attention produces errors
between $28.1$ and $30.9$\,mm
(\cref{tab:sup-circularity}).

Both variants exhibit a gradual increase
in scale error as object sizes depart from
the category mean, while the full model
achieves lower hand-depth and scale errors
in every group.
These results complement the joint reconstruction
ablations in the main paper: bidirectional
hand--object reasoning improves the hand
geometry used as the metric reference while
retaining the benefits of hand-anchored
estimation across different object sizes.

\begin{table}[H]
  \centering
  \scriptsize
  \setlength{\tabcolsep}{7pt}
  \begin{tabular*}{0.85\columnwidth}{@{\extracolsep{\fill}}@{}lcccc@{}}
    \toprule
    & \multicolumn{2}{c}{Full model}
    & \multicolumn{2}{c}{w/o Bidir.\ (retrained)} \\
    \cmidrule(lr){2-3}
    \cmidrule(l){4-5}
    Size deviation
      & Scale (\%) & Root (mm)
      & Scale (\%) & Root (mm) \\
    \midrule
    Small
      & \textbf{3.9} & \textbf{13.6}
      & 4.8 & 28.1 \\
    Medium
      & \textbf{5.0} & \textbf{15.0}
      & 6.8 & 28.1 \\
    Large
      & \textbf{7.8} & \textbf{15.6}
      & 9.2 & 30.9 \\
    \bottomrule
  \end{tabular*}
  \caption{
    \textbf{Hand refinement across physical
    object sizes.}
    Median scale and hand root-depth errors
    for the size-deviation groups defined in
    \cref{tab:sup-size-buckets}.
  }
  \label{tab:sup-circularity}
\end{table}

\paragraph{Variation in hand size.}
Hand-derived metric information naturally
depends on the estimated physical dimensions
of the hand.
We examine reconstruction accuracy across
three groups of hands defined by their
ground-truth wrist-to-middle-knuckle length,
with median lengths of $89$, $96$, and
$101$\,mm.

Median signed object-scale error changes
from $-2.8\%$ in the smallest hand-size
group to $-5.3\%$ in the largest, with
a fitted log-scale error slope of $-0.25$
against log hand length and a correlation
of $-0.11$.
Despite this modest scale bias, reconstruction
accuracy remains relatively consistent,
with ADD-S10 ranging from $67.1\%$ to
$69.7\%$ across the three groups.
These results characterize the effect of
hand-size variation within the adult range
represented in our evaluation data.

\paragraph{Hand localization across manipulation distances.}
We evaluate the accuracy of the hand-derived
metric reference across different camera-space
distances.
Valid hands are grouped according to their
ground-truth wrist depth, with median depths
of $489$, $593$, and $677$\,mm.

The corresponding median signed wrist-depth
errors after refinement are $+5.9$, $+5.5$,
and $-2.9$\,mm, compared with approximately
$+67$ to $+79$\,mm for the WiLoR initialization.
A linear fit of predicted against ground-truth
depth yields a slope of $0.98$ for the full
model ($1.04$ with generated templates),
compared with $1.17$ for WiLoR.

The refined hand geometry follows the
variation in camera-space distance across
the evaluated manipulation range, providing
a more accurate metric reference for
object reconstruction.

\subsection{Retrained Depth-Readout Variants}
\label{sec:sup-mech-retrain}

We further study the contributions of
joint aggregation and patch-dependent
depth correction within the hand-conditioned
depth branch.
Unlike the bidirectional attention ablation
in the main paper, these variants modify
only the depth readout while retaining
hand--object feature exchange in the
MoT backbone.

We train two simplified readout variants
and a control model under the same reduced
three-stage schedule, using $2$M, $1$M,
and $1$M samples for Stages~1--3,
respectively.
All runs use one GPU and seed $0$.
The full-budget component ablations are
reported in \cref{sec:sup-ablation-full}.

The first variant replaces learned
patch-to-joint attention with uniform
weights over valid joints while retaining
the learned per-patch depth residual.
As shown in \cref{tab:sup-readout-retrain},
it achieves $68.1\%$ ADD-S10 on unseen
rigid objects, compared with $68.6\%$
for the control (difference $-0.5$
percentage points, 95\% CI $[-4.6,3.6]$).
Learned and uniform joint aggregation
thus achieve similar accuracy on this
subset under the reduced training schedule.

The second variant additionally replaces
the per-patch residual with a single
learned depth offset per frame.
ADD-S10 decreases to $63.8\%$ on unseen
rigid objects and $62.5\%$ with generated
rigid templates, corresponding to
differences of $-4.9$ and $-7.1$
percentage points relative to the control.
The respective 95\% confidence intervals
are $[-8.7,-1.3]$ and $[-14.0,-1.7]$,
and both differences remain significant
under object-level bootstrap resampling.
Median relative object-depth error also
increases from $3.1\%$ to $3.6\%$
on unseen rigid objects.

These comparisons highlight the importance
of modeling depth relationships between
hand joints and individual object surfaces.
The hand provides the metric reference,
while patch-dependent corrections allow
the readout to account for spatially
varying hand--object configurations.
Within this reduced-budget setting,
the results provide clearer evidence
for the contribution of local depth
correction than for learned joint weighting.

\begin{table}[H]
  \centering
  \scriptsize
  \setlength{\tabcolsep}{12pt}
  \begin{tabular*}{0.85\columnwidth}{@{\extracolsep{\fill}}@{}lccc@{}}
    \toprule
    Readout (retrained)
      & Unseen & Gen. & Art. \\
    \midrule
    Learned weights + per-patch res.\ (control)
      & \textbf{68.6} & \textbf{69.6} & 97.8 \\
    Uniform weights + per-patch res.
      & 68.1 & 63.0 & \textbf{99.6} \\
    Uniform weights + one offset per frame
      & 63.8 & 62.5 & 96.0 \\
    \bottomrule
  \end{tabular*}
  \caption{
    \textbf{Retrained depth-readout variants.}
    ADD-S10 (\%) on unseen-test objects.
    Paired 95\% video-bootstrap intervals
    relative to the reduced-budget control
    are $[-4.6,3.6]$, $[-17.4,2.7]$,
    and $[0.0,4.5]$ for uniform weights,
    and $[-8.7,-1.3]$, $[-14.0,-1.7]$,
    and $[-6.2,1.0]$ for one offset per frame.
    Gen.: generated rigid templates;
    Art.: articulated CAD templates.
    The control is independently trained
    under the reduced schedule, yielding
    $68.64\%$ ADD-S10 on unseen rigid objects,
    compared with $68.55\%$ for the final model.
  }
  \label{tab:sup-readout-retrain}
\end{table}

\section{Evaluation with Detected Inputs}
\label{sec:sup-gtfree}

We extend the unified evaluation to detected
hand and object boxes, replacing the
ground-truth crops used in the main paper.
All methods receive the same object detections
and hand boxes.
Object boxes and masks are obtained from an
open-vocabulary detector, with the selection
procedure fitted on seen objects only.
Hand boxes are obtained from the WiLoR
detector.

Methods requiring object models receive
ground-truth meshes at their metric size,
whereas Prime-HOI receives templates
without known physical scale.

\begin{table*}[t]
  \centering
  \scriptsize
  \setlength{\tabcolsep}{12pt}
  \resizebox{\textwidth}{!}{%
  \begin{tabular}{@{}llccc@{}}
    \toprule
    Method (detected boxes only)
      & Object input
      & ADD-S10
      & TACO / HOI4D / HOT3D
      & $\Delta$ [95\% CI] \\
    \midrule
    Prime-HOI
      & unscaled template
      & \textbf{49.5}
      & 45.2 / 64.9 / 41.9
      & -- \\
    FoundationPose, MoGe-2 $\times$
    our refined hands (per frame)
      & metric mesh
      & 48.1
      & 47.7 / 45.6 / 57.4
      & $-1.3$ [$-7.4,4.9$] \\
    FoundationPose, MoGe-2 $\times$
    WiLoR hands (per video)
      & metric mesh
      & 26.5
      & 23.1 / 23.1 / 56.8
      & $-23.0$ [$-30.2,-16.2$] \\
    MegaPose
      & metric mesh
      & 25.9
      & 25.5 / 15.5 / 53.4
      & $-23.6$ [$-30.6,-16.2$] \\
    HORT + WiLoR
      & none
      & 32.9
      & 35.8 / 16.9 / 50.9
      & $-16.6$ [$-24.7,-8.4$] \\
    \bottomrule
  \end{tabular}
  }%
  \caption{
    \textbf{Metric reconstruction with detected
    hand and object boxes.}
    ADD-S10 (\%) on unseen-test rigid objects.
    All methods use the same detected boxes.
    $\Delta$ denotes the ADD-S10 difference
    relative to Prime-HOI in percentage points,
    with paired 95\% bootstrap confidence
    intervals over videos.
  }
  \label{tab:sup-gtfree}
\end{table*}

\paragraph{Metric reconstruction with detected boxes.}
As reported in \cref{tab:sup-gtfree},
Prime-HOI achieves $49.5\%$ ADD-S10 on
unseen rigid objects.
FoundationPose with MoGe-2 depth calibrated
per frame using our refined hands achieves
$48.1\%$, with a paired difference whose
confidence interval includes zero.
The configuration using the initial WiLoR
hands achieves $26.5\%$, while MegaPose and
HORT obtain $25.9\%$ and $32.9\%$,
respectively.

The improvement obtained by calibrating
FoundationPose with our refined hands
further illustrates the usefulness of
interaction-derived metric information.
Under detected inputs, Prime-HOI achieves
comparable reconstruction accuracy to
the strongest evaluated baseline while
using an unscaled object template rather
than a metric mesh.

\paragraph{Effect of object detection.}
Reliable object localization is important
for establishing image-to-template
correspondences.
Moving from the unified evaluation to
detected inputs reduces Prime-HOI's
ADD-S10 from $68.6\%$ to $49.5\%$.
FoundationPose with our refined hands
decreases from $52.6\%$ to $48.1\%$
when replacing ground-truth object crops
with detected ones.

The quality of object detection varies
across datasets.
The proportion of frames with a detected
object box of IoU $\geq 0.5$ is $36\%$
on TACO, compared with $91\%$ on HOI4D
and $78\%$ on HOT3D.
Identifying the manipulated tool on TACO
is particularly challenging.

On frames with detection IoU $\geq 0.5$,
Prime-HOI achieves $63.5\%$ ADD-S10,
compared with $23.4\%$ on the remaining
frames.
FoundationPose calibrated with our refined
hands achieves $62.3\%$ and $21.9\%$
on the same subsets.
For the higher-IoU subset, the paired
difference relative to Prime-HOI is
$-1.2$ percentage points (95\% CI
$[-10.1,7.7]$).

Within this subset, Prime-HOI achieves
$68.2\%$ ADD-S10 on HOI4D, compared
with $47.7\%$ for FoundationPose.
FoundationPose achieves higher accuracy
on TACO ($72.6\%$ vs.\ $66.2\%$)
and HOT3D ($58.9\%$ vs.\ $42.9\%$).

Both methods benefit from accurate
object detections, while their relative
performance varies across datasets.
These results establish the performance
of hand-anchored metric reconstruction
under detected inputs and identify
object detection as an important
factor for further improving reconstruction
in unconstrained egocentric manipulation.

\section{Limitations}
\label{sec:sup-limitations}
\paragraph{Generalization and interaction coverage.}
Prime-HOI is trained on $390$ physical
objects spanning diverse manipulation
scenarios. Using both scanned and
generated templates increases the
diversity of geometric representations
available during training.
Our evaluation demonstrates transfer
to unseen physical instances within
represented object categories.
Extending the training pool to additional
categories, hand appearances, and
interaction patterns would allow
broader generalization to be explored.
The current framework reconstructs
one manipulated object at a time;
simultaneous interactions involving
multiple objects remain an extension
of the current setting.

\paragraph{Template geometry and coordinate frames.}
The reconstruction framework supports
templates without known physical scale,
including generated rigid meshes in
their native coordinate frames.
The current HOI4D rigid and generated
articulated templates use reference-aligned
orientations.

Our template-frame experiments show
that metric scale recovery remains
relatively stable under arbitrary
frame rotations, while orientation
estimation is more sensitive to
these changes. Improving rotational
generalization would further extend
the flexibility of template-based
localization.

For articulated objects, reconstruction
accuracy also depends on the quality
of the supplied part geometry and
joint parameters. On the $157$ paired
evaluation frames with generated
articulated templates, median ADD-S
is $34.8$\,mm, compared with
$15.9$\,mm using CAD templates.
The corresponding articulation errors
are $19.3^\circ$ and $2.4^\circ$.
More accurate articulated template
generation and joint estimation
would improve reconstruction with
these assets.

\paragraph{Reliability of metric references.}
Hand-anchored scale recovery depends
on the accuracy of the estimated
camera-space hand geometry, particularly
under substantial occlusion.
Our evaluation covers adult hands
and typical egocentric manipulation
distances; substantially different
hand sizes, gloves, and interaction
distances are not evaluated.

The framework also assumes calibrated
camera intrinsics. Perturbing the
focal length by $\pm10\%$ affects
both hand and object depth, reducing
unseen rigid ADD-S10 from $68.6\%$
to $28.9\%$ and $45.1\%$.
Object-scale error remains comparatively
stable, at $5.7\%$ and $7.1\%$.
Joint estimation of camera parameters
and interaction geometry is a
potential direction for extending
the framework to uncalibrated imagery.

\section{Additional Qualitative and Temporal Visualizations}
\label{sec:sup-temporal}

\subsection{Temporal Hand--Object Reconstruction on Articulated Objects}
\label{sec:sup-temporal-arctic}

The generated ARCTIC templates in these figures are registered to the
ground-truth frame (\cref{sec:sup-frame-labels}).
We complement the single-frame comparisons in the main paper with
six temporally ordered ARCTIC sequences: waffle iron, ketchup,
notebook, microwave, laptop, and box. Each figure contains five sampled frames
arranged from left to right in temporal order. Each row corresponds
to one reconstruction method or reference: ArcticNet-SF,
JointTransformer, HOPformer, Prime-HOI with a generated mesh,
Prime-HOI with the ground-truth mesh, and the ground truth itself.
Reconstructions are overlaid on the corresponding RGB frames.
The rightmost column presents an allocentric 3D visualization of the
hand--object trajectories over the sequence, making the spatial
configuration and evolution of the interaction visible beyond the
input camera viewpoint.

These visualizations illustrate frame-wise reconstruction behaviour
across changing hand poses, object orientations, and occlusions.
They are qualitative observations rather than a quantitative measure
of temporal stability: Prime-HOI processes frames independently and
does not apply an explicit temporal smoothing or optimization stage.

\begin{figure*}[!t]
  \centering
  \includegraphics[width=0.8\textwidth]{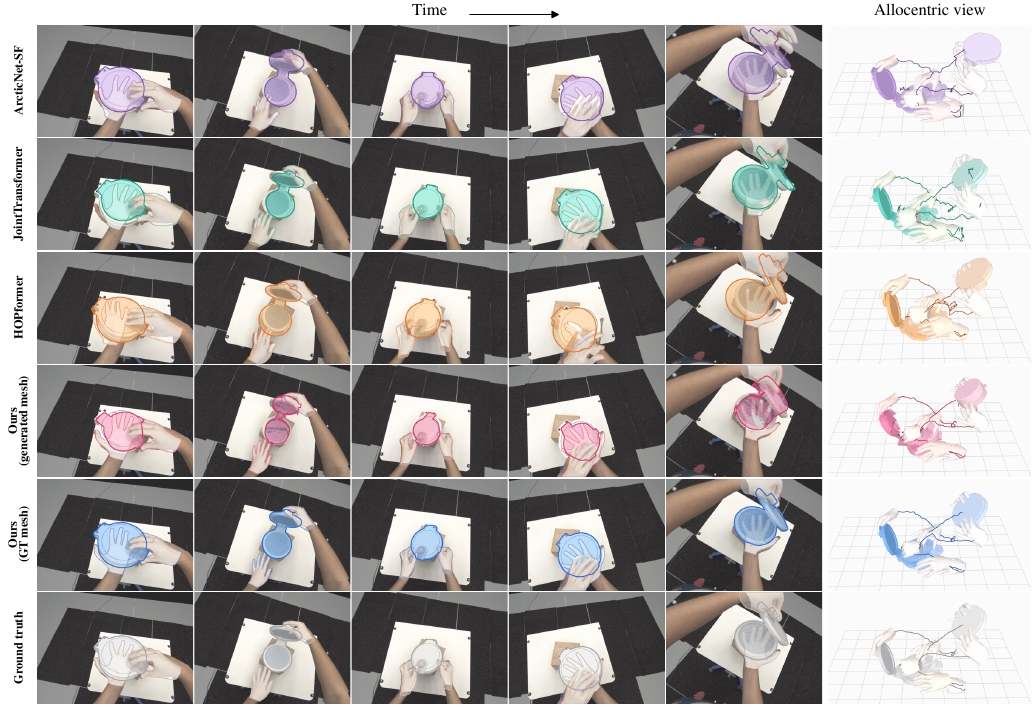}
  \caption{\textbf{Temporal reconstruction of a waffle iron on ARCTIC.}
  Five temporally ordered frames show RGB overlays for ArcticNet-SF,
  JointTransformer, HOPformer, Prime-HOI using generated and
  ground-truth meshes, and the ground truth (rows, top to bottom).
  The rightmost column provides allocentric 3D views of the
  corresponding hand--object trajectories throughout the sequence.}
  \label{fig:sup-temporal-waffleiron}
\end{figure*}

\begin{figure*}[t]
  \centering
  \includegraphics[width=0.8\textwidth]{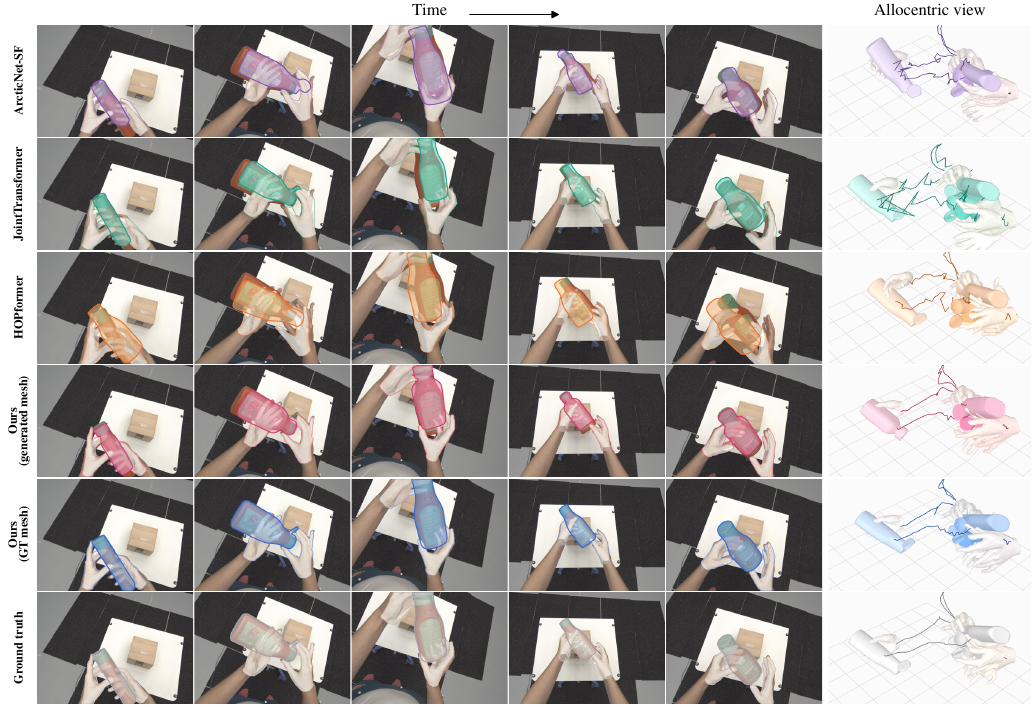}
  \caption{\textbf{Temporal reconstruction of a ketchup on ARCTIC.}
  RGB overlays are shown at five successive sampled time points,
  with methods and ground truth arranged in the same top-to-bottom
  order. The final column shows
  the reconstructed hand--object trajectories from an allocentric
  3D viewpoint, allowing comparison of relative placement across
  the manipulation sequence.}
  \label{fig:sup-temporal-ketchup}
\end{figure*}

\begin{figure*}[t]
  \centering
  \includegraphics[width=0.8\textwidth]{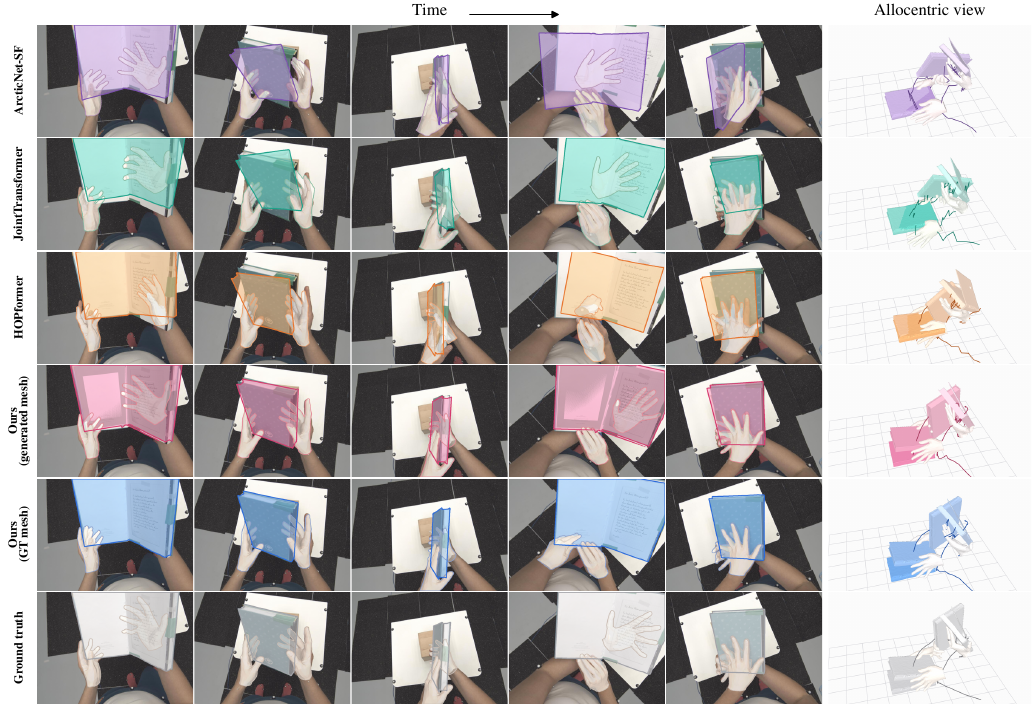}
  \caption{\textbf{Temporal reconstruction of a notebook on ARCTIC.}
  RGB overlays are shown at five successive sampled time points,
  with methods and ground truth arranged in the same top-to-bottom
  order as \cref{fig:sup-temporal-waffleiron}. The final column shows
  the reconstructed hand--object trajectories from an allocentric
  3D viewpoint, allowing comparison of relative placement across
  the manipulation sequence.}
  \label{fig:sup-temporal-notebook}
\end{figure*}

\begin{figure*}[t]
  \centering
  \includegraphics[width=0.8\textwidth]{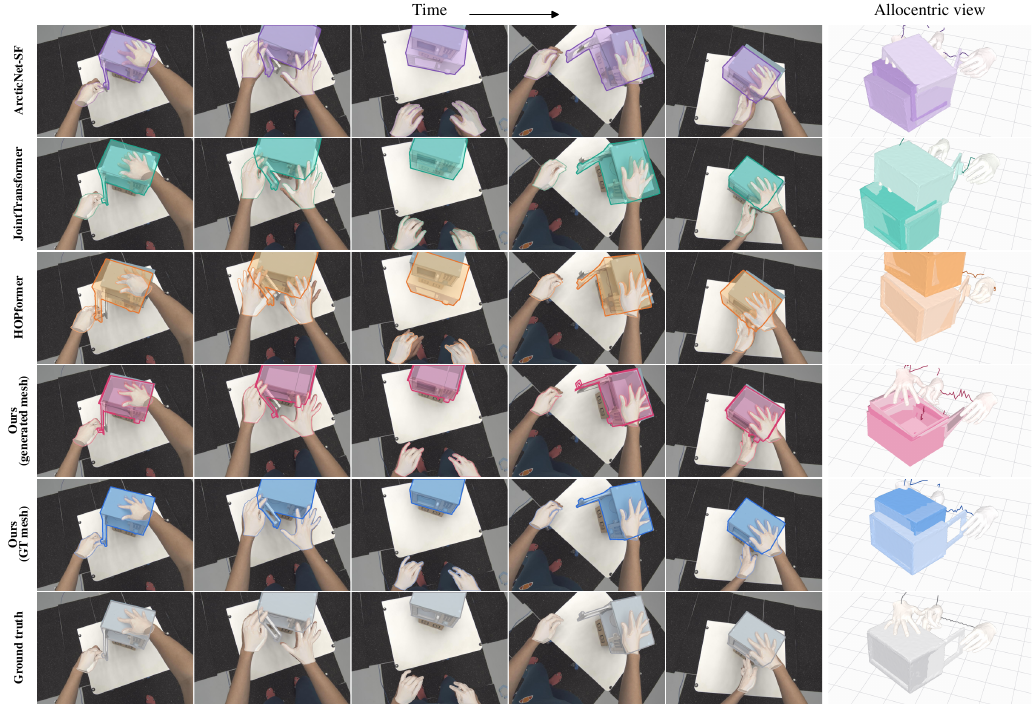}
  \caption{\textbf{Temporal reconstruction of a microwave on ARCTIC.}
  The first five columns show time-ordered RGB overlays of the
  reconstruction methods and ground truth.}
  \label{fig:sup-temporal-microwave}
\end{figure*}

\begin{figure*}[t]
  \centering
  \includegraphics[width=0.8\textwidth]{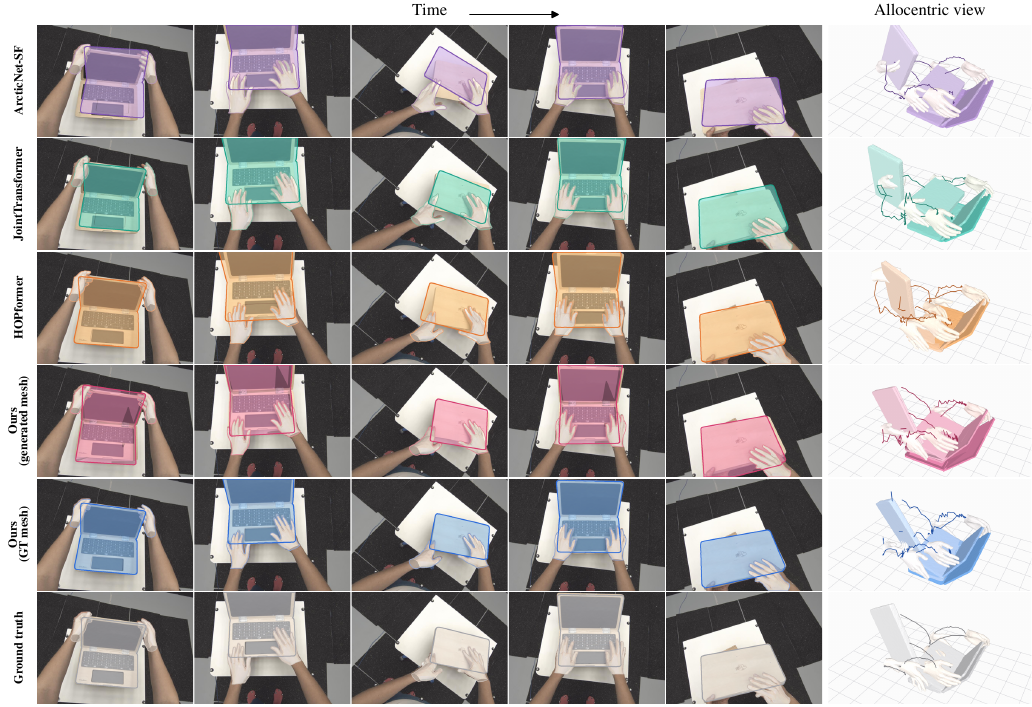}
  \caption{\textbf{Temporal reconstruction of a laptop on ARCTIC.}
  Five sampled time steps are shown from left to right as RGB
  overlays. The rows compare ArcticNet-SF, JointTransformer,
  HOPformer, Prime-HOI with generated and ground-truth meshes,
  and the ground truth. The rightmost allocentric column depicts
  each method's reconstructed 3D hand--object trajectories across
  the sequence.}
  \label{fig:sup-temporal-laptop}
\end{figure*}

\begin{figure*}[t]
  \centering
  \includegraphics[width=0.8\textwidth]{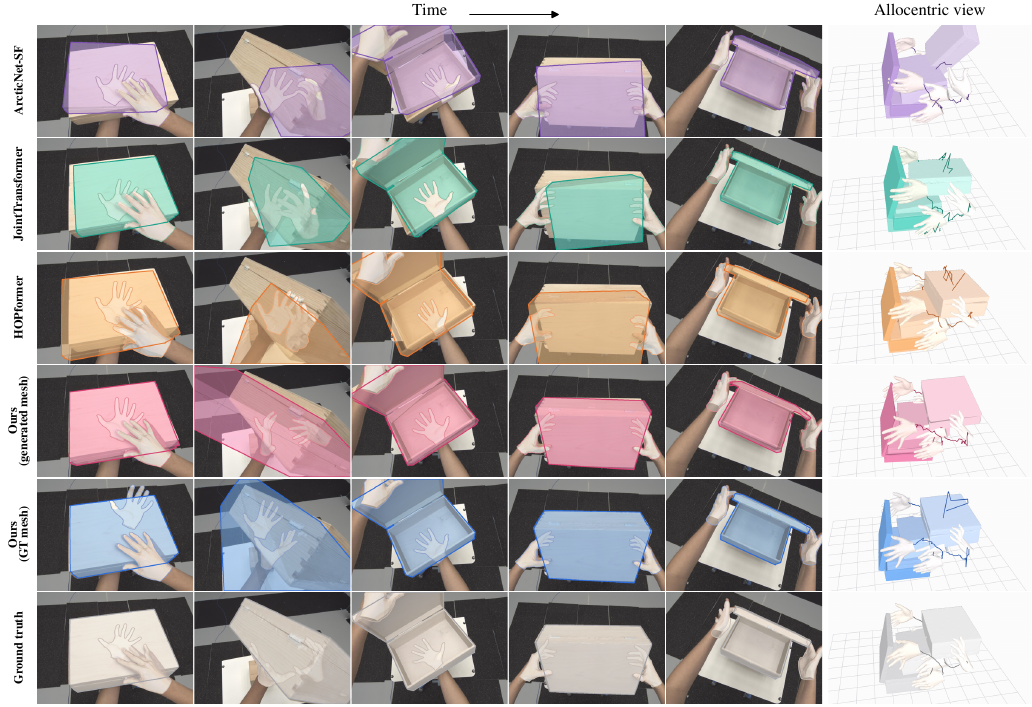}
  \caption{\textbf{Temporal reconstruction of a box on ARCTIC.}
  The last column shows allocentric 3D hand--object trajectories,
  complementing the image-view comparisons with a view of spatial
  placement over time.}
  \label{fig:sup-temporal-box}
\end{figure*}

\subsection{Additional Rigid-Object Visualizations on TACO}
\label{sec:sup-taco-qual}

We provide additional qualitative results on the TACO
dataset to illustrate Prime-HOI's rigid-object
reconstruction performance. These examples complement
the comparisons in the main paper and further demonstrate
the use of generated object templates for metric
hand-object reconstruction.

\begin{figure*}[t]
    \centering
    \includegraphics[width=0.8\textwidth]{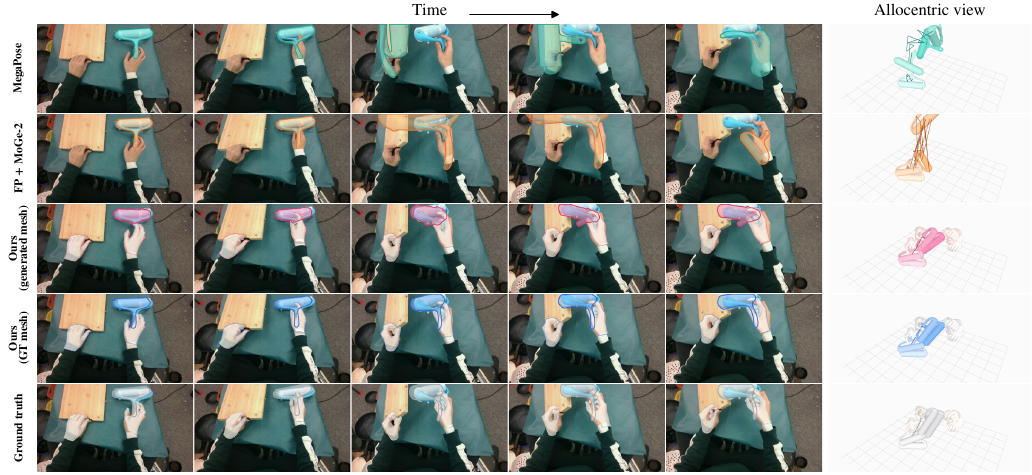}
    \caption{\textbf{Additional qualitative results on TACO.}
    Visualization of rigid-object reconstructions using
    ground truth and generated object templates. These examples illustrate
    the estimated object poses and their spatial
    configurations relative to the interacting hands.}
    \label{fig:sup-taco-rigid}
\end{figure*}

\end{document}